\documentclass[letterpaper]{article} 
\usepackage[hyphens]{url}  
\usepackage{graphicx} 
\usepackage{natbib}  
\usepackage{caption} 
\usepackage{algorithm}
\usepackage{algorithmic}

\usepackage{newfloat}
\usepackage{listings}
\DeclareCaptionStyle{ruled}{labelfont=normalfont,labelsep=colon,strut=off} 
\floatstyle{ruled}
\newfloat{listing}{tb}{lst}{}
\floatname{listing}{Listing}

\usepackage{booktabs}

\usepackage{comment}

\usepackage{amssymb}
\usepackage{amsmath}
\usepackage{amsthm}
\usepackage{mathrsfs}

\usepackage{multicol}

\usepackage{lipsum,lmodern}
\usepackage[most]{tcolorbox}
\usetikzlibrary{shapes.geometric,arrows}
\usepackage{colortbl}
\usepackage{todonotes}

\usepackage{tikz}
\usetikzlibrary{positioning,arrows.meta}
\usepackage{booktabs}
\usepackage{xcolor}
\usepackage{tikz}
\usetikzlibrary{positioning}   
\usetikzlibrary{fit} 
\usetikzlibrary{arrows.meta}
\usepackage{todonotes}
\usepackage{newfloat}
\usepackage{listings}
\DeclareCaptionStyle{ruled}{labelfont=normalfont,labelsep=colon,strut=off} 
\floatstyle{ruled}
\newfloat{listing}{tb}{lst}{}
\floatname{listing}{Listing}
\newtheorem{definition}{Definition}
\newtheorem{proposition}{Proposition}
\newtheorem{corollary}{Corollary}
\newtheorem{example}{Example}
\newtheorem{lemma}{Lemma}
\newtheorem{property}{Property}
\newtheorem{theorem}{Theorem}
\newtheorem{mytheorem}{Theorem}

\newcommand{\bH}{{\mathbf{H}}} 
\newcommand{\cA}{{\mathcal{A}}}
\newcommand{\cR}{{\mathcal{R}}}
\newcommand{\cS}{{\mathcal{S}}}
\newcommand{\cP}{{\mathcal{P}}}
\newcommand{\PA}{\mathtt{N_a}}
\newcommand{\PP}{\mathtt{N_p}}

\newcommand{\la}{\langle}
\newcommand{\ra}{\rangle}

\newcommand{\ww}{\mathbf{w}}
\newcommand{\cc}{\mathbf{c}}

\newcommand{\attp}{\mathbf{Att}}
\newcommand{\Prem}{\mathbf{Pr}}
\newcommand{\Dep}{\mathbf{Dep}}

\newcommand{\wag}{\mbb{G}}
\newcommand{\bS}{\mathbf{S}}
\newcommand{\bG}{\mathbf{G}}

\newcommand{\f}{\mathbf{f}}
\newcommand{\g}{\mathbf{g}}
\newcommand{\h}{\mathbf{h}}

\renewcommand{\aa}{\mathbf{a}}
\newcommand{\p}{\mathbf{p}}
\newcommand{\ff}{\tilde{\mathbf{f}}}
\newcommand{\gp}{\tilde{\mathbf{g}}}
\newcommand{\hh}{\mathbf{r}}
\newcommand{\mbb}[1]{\ensuremath\mathbb{#1}}
\renewcommand{\pm}{\mbb{PM}}
\newcommand{\emm}{\mbb{EM}}
\newcommand{\am}{\mbb{AM}}

\newcommand{\bHcomp}{{\bG = \la\cA,\cP,\cS,\cR,\ww\ra \in \wag}} 
\newcommand{\bHpcomp}{{\bG =\la\cA, \cP,\cS,\cR,\ww\ra}} 
 \newcommand{\xx}{\mathbf{x}}

\newenvironment{exs}[1]{\begin{trivlist}\item[]\hspace*{0.3cm}\textsc{Example \ref{#1} (Cont)}\em}{\end{trivlist}} 

\title{A General Framework for Premise-Centric Evaluation of Argument Strength}

\author{Leila Amgoud \\
    CNRS -- IRIT,  Toulouse, France \\
    amgoud@irit.fr}

\date{}

\begin{document}

\maketitle


\begin{abstract}
Existing semantics for weighted argumentation aggregate premise weights into a single argument weight and translate premise-level attacks into attacks between arguments. Consequently, attack effects are propagated at the argument level, obscuring the role of aggregation operators and potentially producing evaluations that fail to reflect the actual strengths of individual premises.

To overcome these limitations, we introduce \emph{premise-centric argumentation frameworks}, which treat premises as first-class entities and explicitly represent attacks against them. We establish a premise-centric evaluation process in which premises are first evaluated according to the attacks they receive, and argument strengths are then derived by aggregating the strengths of their premises. We identify a set of principles that gradual semantics in this framework should satisfy and develop a general family of semantics that meets them. Finally, we present three representative instances of this family and establish computational complexity result for evaluating both premises and arguments.
\end{abstract}

\section{Introduction}

Argumentation is a powerful reasoning paradigm whose central notion is the \emph{argument}, understood as a set of \emph{premises} put forward in support of a \emph{claim} \cite{hofa2}. 
In many applications, premises are assigned weights representing, for instance, their degrees of certainty \cite{BDP93}, the importance of the values they promote \cite{Bench03}, or the relevance of decision criteria \cite{fargier}. 
Premises may also be challenged by other arguments, thereby weakening their strength and, consequently, their weights. As argued in \cite{Pollock}, the strength of an argument---that is, the degree of justification it provides for its claim---depends on the quality of its premises. Assessing argument strength therefore requires accounting not only for the initial weights of premises but also for the interactions that may affect them.

A large body of work has proposed semantics for evaluating argument strength \cite{Dung95,CayrolL05,AB13b}. These approaches rely on argumentation frameworks in which arguments are treated as atomic entities, abstracting away from their internal structure. To accommodate premise weights, they first combine them through an \emph{aggregation operator} to obtain an initial weight for each argument. A classical example is the \emph{weakest-link principle}, widely used for deductive arguments, which assigns an argument the weight of its least certain premise \cite{BDP93}. Similarly, attacks on premises are abstracted into a binary attack relation between arguments. Consequently, both the weights of individual premises and the interactions affecting them are reduced to argument-level information before the evaluation process even begins. Although useful in many settings, this abstraction has two important limitations.

\vspace{0.1cm}
\noindent\textbf{(i) Loss of aggregation semantics.}
Aggregation operators do more than compute initial argument weights: they determine how the strengths of individual premises combine to support a claim, thereby giving \textit{semantic meaning} to argument strength. For example, under the weakest-link principle in possibilistic logic, an argument's strength represents the certainty degree of its claim. However, existing approaches retain only the resulting aggregated value and discard the aggregation operator itself. They thus lose the semantic interpretation that the operator gives to argument strength.

\vspace{0.1cm}
\noindent\textbf{(ii) Incorrect propagation of attacks.}
Attacks target premises and should therefore affect argument strength through the aggregation of the premises' updated strengths. Existing semantics reverse this natural order of evaluation: they first aggregate premise weights into an argument weight and then apply attacks directly to the argument. By doing so, they disregard which premise is actually targeted and how that premise contributes to the argument's strength. Consequently, the impact of an attack may be misrepresented, leading to argument evaluations that no longer reflect the strengths of their supporting premises.

\vspace{0.1cm}
\noindent To illustrate this problem, consider the deductive arguments
$A=\langle\{x, x\leadsto y\},y\rangle$ and
$B=\langle\{z, z\leadsto \neg y\},\neg y\rangle$, where the certainty degrees of the premises are:
$\cc(x) = 0.5$, $\cc(x\leadsto y) = \cc(z\leadsto \neg y) = 0.8$, and $\cc(z) = 0.3$.
According to the weakest-link principle, their initial weights are
$\ww(A)=\min(0.5,0.8)=0.5$ and
$\ww(B)=\min(0.3,0.8)=0.3$.
Consider the H-Categorizer gradual semantics \cite{BH01}, which assigns each argument $A$ with initial weight $\ww(A)$ a value
$\delta(A)$ such that:


\[
\delta(A) =
\begin{cases}
\ww(A)                   & \text{if } A \mbox{ is unattacked}, \\[1mm]
\frac{\ww(A)}{1+\sum\limits_{B_i \text{ attacks } A}\delta(B_i)} & \text{otherwise.}
\end{cases}
\]

When neither $A$ nor $B$ is attacked, 
$\delta(A)=0.5$ and $\delta(B)=0.3$. 
Thus, \emph{$y$ is more plausible than $\neg y$}.
Suppose that an unattacked argument $C$, with $\ww(C)=1$, undermines the premise $x\leadsto y$. 
The semantics takes the graph shown below as input and produces the evaluations displayed on its right. 

\begin{center}
\begin{minipage}{0.45\linewidth}
\centering
\begin{tikzpicture}
[node distance=0.3cm,
every node/.style={align=center, minimum width=0.5cm, minimum height=0.5cm},
->,>=stealth]
\node (c) [rounded corners, draw,label=above:{$1.0$}] {$C$};
\node (a) [rounded corners, draw,right=of c,label=above:{$0.5$}] {$A$};
\node (b) [rounded corners, draw,right=of a,label=above:{$0.3$}] {$B$};
\draw (c) -> (a);
\end{tikzpicture}
\end{minipage}
\hfill
\begin{minipage}{0.5\linewidth}
\[
\delta(A)=\frac{\ww(A)}{1+\delta(C)}=0.25
\]
\[
\delta(B)=0.3 \qquad \delta(C)=1.0
\]
\end{minipage}
\end{center}

\noindent Since $\delta(B)>\delta(A)$, the ordering of the claims of $A$ and $B$ is reversed: \emph{$\neg y$ becomes more plausible than $y$}.
This reversal exposes a serious flaw of argument-level attack propagation: the attack is propagated through the weight of the unattacked premise $x$, namely $\ww(A)=\cc(x)$, rather than through that of the targeted premise $x\leadsto y$. 

A premise-centric evaluation yields a different and more faithful result. The attack first modifies the strength of the premise it targets. Applying  H-Categorizer to \(x\leadsto y\) yields the revised certainty degree
$\frac{\cc(x\leadsto y)}{1+\ww(C)}=0.4.$
All other (non-attacked) premises keep their initial weights. Aggregating the updated premise strengths gives
$\ww(A)=\min(0.5,0.4)=0.4$ and $\ww(B)=0.3$.
Hence, \(\ww(A)>\ww(B)\), and \emph{\(y\) remains more plausible than \(\neg y\)}.
Note that the attack weakens $A$, as expected, but not enough to reverse the relative plausibility of the two claims $y, \neg y$. 
This outcome is consistent with the role played by the attacked premise in determining the strength of the argument. \\

To address these limitations, we restore the natural dependency between premises, attacks, and argument strength. In our approach, premises are first evaluated by taking into account their initial weights and the attacks directed against them. The aggregation operator is then applied to their updated strengths to determine the strength of the argument. This \emph{premise-centric evaluation process} preserves the semantic role of aggregation operators and ensures that attacks affect arguments through the premises they target. Consequently, argument strength remains directly grounded in the strengths of its supporting premises.
Our contributions are:

\begin{enumerate}
\item We introduce \emph{premise-centric argumentation frameworks} (PAFs), a bipartite representation comprising weighted premises and arguments, relations linking premises to the arguments they constitute, and relations linking arguments to the premises they attack.

\item We establish a set of principles governing the evaluation of premises and arguments in PAFs.

\item We develop a general family of gradual semantics satisfying these principles.

\item We study three representative instances of this family.

\item We analyze the computational complexity of computing premise and argument strengths under the new semantics.
\end{enumerate}

The paper is organized as follows. We first define PAFs and establish the principles governing their evaluation. 
We then develop a family of semantics and study some instances. Next, we discuss related work before concluding.

\section{Premise-Centric Frameworks}\label{sec:PAFs}

Our primary goal is to define semantics for evaluating the strength of arguments while keeping the underlying argumentation framework as abstract as possible. Since premises play a central role in the evaluation process, and since it is important to identify precisely which premise is targeted by an attack, we adopt a \textit{semi-structured} view of arguments in which each argument is characterized by its premises.  
A natural question then concerns the formal representation formalism. One possibility would be to rely on a logical language from existing structured argumentation systems, such as ABA \cite{Bondarenko1997} or  DeLP \cite{garcia}. However, this would tie the framework to a particular formalism, whereas our objective is to remain \textit{language-independent}. We therefore abstract away from any specific logical language and treat both arguments and premises as abstract entities identified only 
by their names. Throughout the paper, we assume a set $\PP$ of symbols representing \emph{premises} (denoted 
$p_1, p_2, p_3, \ldots$) and a set $\PA$ of symbols representing \emph{arguments} (denoted $a, b, c, \ldots$), with 
$\PA \cap \PP = \emptyset$. Variables $x, y, z, \ldots$ denote arbitrary elements, which may be either arguments or premises. 
Note that argumentation systems may involve facts, (strict or defeasible) rules, and assumptions; all are treated uniformly as premises in $\PP$.

We now introduce \textit{premise-centric argumentation frameworks}, which consist of a set of arguments together with a set of premises. Every argument has at least one premise. This assumption is not restrictive in practice, since arguments with an empty set of premises necessarily support tautologies (eg. $\langle\emptyset, \mbox{fly} \vee \neg \mbox{fly}\rangle$), and can therefore be represented using the distinguished premise $\top$ (eg. $\langle{\top}, \mbox{fly} \vee \neg \mbox{fly}\rangle$), 
as in \cite{Rago25}. 
Premises are connected to the arguments in which they occur through a binary relation, may be undermined by arguments, and are assigned initial weights. 
In addition, arguments themselves are assigned initial weights that are independent of their premises. Such weights reflect 
external considerations, such as the reliability of the argument's source \cite{serena11}. By incorporating both premise weights and argument weights, the framework becomes \textbf{more expressive} than existing approaches that consider only a single type of weight. 

\begin{definition}\label{wSAF}
A \emph{premise-centric argumentation framework} (PAF) is a tuple $\bHpcomp$ such that:
\begin{itemize}
  \item $\cA \subseteq \PA$ and $\cP \subseteq \PP$ are finite sets,
  \item $\cS \subseteq \cP \times \cA$ 
        such that $\forall a \in \cA,\; \exists p \in \cP \text{ with } (p,a) \in \cS$,
  \item $\cR \subseteq \cA \times \cP$, 
  \item $\ww : \cA \cup \cP \to [0,1]$. 
\end{itemize}
Let $\wag$ denote the set of all possible PAFs.
\end{definition}

For all $a \in \cA$ and $p \in \cP$, the notation $(p,a) \in \cS$ indicates that $p$ is a premise of 
the argument $a$, while $(a,p)\in\cR$ means that the argument $a$ attacks the premise $p$. 
A premise is attacked by the same set of arguments regardless of which argument it belongs to. 
Finally, $\ww(a)$ and $\ww(p)$ denote the initial weights of $a$ and $p$, respectively. 
Note that $\cS$ captures \textit{positive} relations, whereas $\cR$ captures \textit{negative} ones. 


\noindent \textbf{Notations.} 
Let $\bHpcomp \in \wag$, $a \in \cA$, $p\in\cP$ and $X \subseteq \cA \cup \cP$. 
$\Prem(a) = \{p \in \cP \mid (p,a) \in \cS\}$ is the set of all premises of $a$ in $\bG$. 
$\attp(p) = \{x \in \cA \mid (x,p) \in \cR\}$ is the set of all arguments attacking $p$ in $\bG$. Let 
$\ww_{\downarrow{X}}: X \to [0,1]$ be such that for each $x \in X$, $\ww_{\downarrow{X}}(x) = \ww(x)$.

Every PAF can be represented as a directed graph in which nodes represent arguments and premises, while edges capture the positive and negative relations between them. 

\begin{example}\label{ex1}	
Let $\bG$ $=$ $\langle\cA$, $\cP$, $\cS$, $\cR$, $\ww\rangle$  
be the PAF depicted below, with 
$\cA$ $=$ $\{a_1$, $a_2$, $a_3\}$, 
$\cP$ $=$ $\{p_1$, $p_2$, $p_3\}$. Positive relations are represented by double-headed arrows, and attacks by single-headed arrows. The classical argumentation framework (AF) representing this PAF is depicted below. 

\begin{center}
\begin{minipage}{0.45\linewidth}
\begin{tikzpicture}[
	node distance=0.4cm and 0.8cm,
	every node/.style={align=center, minimum width=0.6cm, minimum height=0.8cm}, ->, >=stealth
	]
	\node (p1) [circle, fill=orange!25,label=above:{$0.8$}] {$p_1$};
	\node (a1) [rounded corners, fill=blue!20, right=of p1,label=above:{$1.0$}] {$a_1$};
	\node (p3) [circle, fill=orange!20, right=of a1,label=above:{$0.9$}] {$p_3$};
	\node (p2) [circle, fill=orange!25, below=of a1,label=below:{$1.0$}] {$p_2$};
	\node (a2) [rounded corners, fill=blue!20, left=of p2,label=below:{$1.0$}] {$a_2$};
	\node (a3) [rounded corners, fill=blue!20, below=of p3,label=below:{$0.6$}] {$a_3$};
        
	\draw [-{>>[sep=2pt]}] (p1) to  node[midway, above, draw=none] {} (a1);
	\draw (a1) -> (p2) node[midway, right, draw=none] {};
	\draw [-{>>[sep=2pt]}] (p2) to node[midway, below, draw=none] {} (a2);
	\draw (a2) -> (p1) node[midway, left, draw=none] {};
	\draw [-{>>[sep=2pt]}] (p2) to node[midway, left, draw=none] {} (a3);
	\draw [-{>>[sep=2pt]}] (p3) to node[midway, left, draw=none] {} (a3);
\end{tikzpicture}	
\end{minipage}
\begin{minipage}{0.35\linewidth}
\begin{tikzpicture}[
	node distance=0.2cm and 0.5cm,
	every node/.style={align=center, minimum width=0.6cm, minimum height=0.8cm}, ->, >=stealth
	]  
    \node (a0) [draw=none] {$\ $};
	\node (a2) [rounded corners, fill=blue!20,right=of a0,label=above:{$1.0$}] {$a_2$};
	\node (a1) [rounded corners, fill=blue!20, right=of a2,label=above:{$1.0$}] {$a_1$};
	\node (a3) [rounded corners, fill=blue!20, right=of a1,label=above:{$0.6$}] {$a_3$};
	\node (b) [below=of a1] {Classical AF}; 
    
	\draw (a1) -> (a2) node[midway, right, draw=none] {};
	\draw (a2) -> (a1) node[midway, left, draw=none] {};
    \draw (a1) -> (a3) node[midway, left, draw=none] {};
    Classical AF
\end{tikzpicture}	          
\end{minipage}  
\end{center}

\begin{itemize}
    \item $\Prem(a_1) = \{p_1\}$,  $\Prem(a_2) = \{p_2\}$, $\Prem(a_3) = \{p_2, p_3\}$.
    \item $\attp(p_1) = \{a_2\}$,  $\attp(p_2) = \{a_1\}$, $\attp(p_3) = \emptyset$. 
\end{itemize}  
\end{example}	

We next define paths and cycles in PAFs. 

\begin{definition}
Let $\bG = \langle \cA, \cP, \cS, \cR, \ww \rangle \in \wag$.   
\begin{itemize}
\item Let $x,y \in \cA \cup \cP$. A \emph{directed path from $x$ to $y$} is a finite sequence 
$(x_1, x_2, \dots, x_n)$, with $n > 1$, such that:
\begin{enumerate}
    \item $x_i \in \cA \cup \cP$, for all $i = 1, \dots, n$;
    \item $x_1 = x$ and $x_n = y$; 
    \item for each $i = 1, \dots, n-1$, $(x_i, x_{i+1}) \in \cS \cup \cR$. 
\end{enumerate}
\item A \emph{cycle} is a path $(x_1, \dots, x_n)$ where $x_1 = x_n$. 
\item $\bG$ is \emph{acyclic} if it contains no cycles; else, it is \emph{cyclic}. 
\end{itemize}
\end{definition}

The \textit{dependency framework} induced by an element $x$ in a PAF is the sub-PAF consisting of all arguments and premises that are connected to $x$ through a directed path.

\begin{definition}\label{dep}  
Let $\bG = \langle \cA, \cP, \cS, \cR, \ww \rangle \in \wag$ and $x \in \cA \cup \cP$.  
The \emph{dependency framework} induced by $x$ is 
$\bG_x = \langle \cA_x, \cP_x, \cS_x, \cR_x, \ww_x \rangle \in \wag$ such that:

\begin{itemize}
\item $\cA_x = \cA \cap (\mathtt{Anc}(x) \cup \{x\})$ 
\item 
      $\cP_x = \cP \cap (\mathtt{Anc}(x) \cup \{x\})$ 
\item $\cS_x = \cS \cap (\cP_x \times \cA_x)$ 
\item $\cR_x = \cR \cap (\cA_x \times \cP_x)$ 
\item $\ww_x = \ww_{\downarrow{\cA_x \cup \cP_x}}$ 
\end{itemize}
where $\mathtt{Anc}(x)$ = $\{ y \in \cA \cup \cP \mid$ there exists a directed path from $y$ to $x\}$, i.e., 
the set of all \emph{ancestors} of $x$.
\end{definition}

\begin{exs}{ex1}
Below are the dependency frameworks induced by $p_3$, $a_3, a_1$ in $\bG$. 
\begin{itemize}
\item $\bG_{p_3} = \langle \cA_{p_3}, \cP_{p_3}, \cS_{p_3}, \cR_{p_3}, \ww_{p_3} \rangle$, where 
    $\cA_{p_3} = \emptyset$,   
    $\cP_{p_3} = \{p_3\}$, 
    $\cS_{p_3} = \cR_{p_3} = \emptyset$ , 
    $\ww_{p_3} = \ww_{\downarrow{\{p_3\}}}$.   
    
\item $\bG_{a_3} = \bG$.
\item $\bG_{a_1}$ $=$ $\langle \cA_{a_1}$, $\cP_{a_1}$, $\cS_{a_1}$, $\cR_{a_1}$, $\ww_{a_1}\rangle$,  where 
    $\cA_{a_1}$ $=$ $\{a_1$, $a_2\}$,              
    $\cP_{a_1}$ $ =$ $\{p_1$, $p_2\}$,
    $\cS_{a_1}$ $=$ $\{(p_1,a_1)$, $(p_2,a_2)\}$,   
    $\cR_{a_1}$ $=$ $\{(a_1,p_2)$, $(a_2,p_1)\}$, 
    $\ww_{a_1}$ $=$ $\ww_{\downarrow{\{a_1,a_2,p_1,p_2\}}}$.   
\end{itemize} 
\end{exs}
\section{Semantics for PAFs}\label{sec:axioms}

Our approach evaluates premises and arguments jointly: a semantics assigns to each element of a PAF a strength value in $[0,1]$, where higher values indicate greater strength.

\begin{definition}\label{sem:arg}
A \emph{semantics} is a function $\bS$ mapping any $\bHcomp$ to $\delta_{\bG}^{\bS}: \cA \cup \cP \rightarrow [0,1]$. 
For any $x \in \cA \cup \cP$, $\delta_{\bG}^{\bS}(x)$ is the \emph{strength degree} of $x$ in $\bG$ under $\bS$; 
$x$ is said to be \textit{inactive} if $\delta_{\bG}^{\bS}(x) = 0$, and \textit{active} else.  
\end{definition}

Premise evaluation closely mirrors argument evaluation in classical argumentation frameworks: premises are assigned initial weights, which may be reduced by attacks. Accordingly, premise evaluation should satisfy the established principles of gradual evaluation introduced in \cite{Amg22}. We recall below the premise-specific reformulations of some of these mandatory principles.

Let us fix an arbitrary PAF $\bG = \la \cA,\cP,\cS,\cR,\ww \ra$ and  
an arbitrary semantics~$\bS$, with $\delta_{\bG}^{\bS}$ is its corresponding function. 

\vspace{0.1cm}
\noindent \textbf{\textit{P-Equivalence}}: 
$\forall p, p' \in \cP$, if
i) $\ww(p) = \ww(p')$,    
ii) there exists a bijective function 
	$f: \attp(p) \to \attp(p')$ s.t. $\forall a \in \attp(p)$, 
	$\delta_{\bG}^{\bS}(a) = \delta_{\bG}^{\bS}(f(a))$,   
then $\delta_{\bG}^{\bS}(p) = \delta_{\bG}^{\bS}(p')$.

\vspace{0.1cm}

\noindent \textbf{\textit{Maximality}}: 
$\forall p \in \cP$, if $\attp(p) = \emptyset$, then $\delta_{\bG}^{\bS}(p)$ = $\ww(p)$.

\vspace{0.1cm}

\noindent \textbf{\textit{Neutrality}}: 
$\forall p, p' \in \cP$, if
i) $\ww(p) = \ww(p')$,     
ii) $\attp(p') = \attp(p) \cup \{a\}$ where $a \notin \attp(p)$ and $\delta_{\bG}^{\bS}(a) = 0$,    
then $\delta_{\bG}^{\bS}(p) = \delta_{\bG}^{\bS}(p')$.

\vspace{0.1cm}

\noindent \textbf{\textit{Weakening}}: $\forall p \in \cP$,  if 
i) $\ww(p) > 0$ and ii) $\exists a \in \attp(p)$ where $\delta_{\bG}^{\bS}(a) > 0$, 
then $\delta_{\bG}^{\bS}(p) \leq \ww(p)$.

\vspace{0.1cm}
\noindent \textbf{\textit{P-Proportionality}}: $\forall p, p' \in \cP$, if i) $\ww(p) \geq \ww(p')$, ii) $\attp(p) = \attp(p')$,
then $\delta_{\bG}^{\bS}(p) \geq \delta_{\bG}^{\bS}(p')$.

\vspace{0.1cm}
\noindent \textbf{\textit{P-Reinforcement}}: $\forall p, p' \in \cP$, if  
	i) $\ww(p) = \ww(p')$, 
	ii) $\attp(p) \setminus \attp(p') = \{a\}$,    
	iii) $\attp(p') \setminus \attp(p) = \{a'\}$,  
	iv) $\delta_{\bG}^{\bS}(a') \geq \delta_{\bG}^{\bS}(a)$, 
then $\delta_{\bG}^{\bS}(p) \geq \delta_{\bG}^{\bS}(p')$.

\vspace{0.1cm}

P-Equivalence states that the strength of a premise is determined solely by two factors: its \textit{initial weight} and the \textit{strengths of its attackers}. The remaining principles specify how these factors influence premise strength. Maximality ensures that an unattacked premise retains its initial weight, while Neutrality guarantees that inactive attackers have no effect on their targets, thus preventing unjustified strength losses. Weakening captures the detrimental effect of active attacks: a premise cannot gain strength when attacked by at least one active argument. P-Proportionality requires that, among premises with the same attackers, a higher initial weight entails a degree of attack at least as high. P-Reinforcement requires stronger attackers to produce at least equal negative impact.  \\


We now introduce \textbf{new} principles for the evaluation of arguments in PAFs. The first four are mandatory, while the fifth depends on the type of arguments under consideration. The first principle states that an argument’s strength is determined exclusively by its two explicit components: its initial weight and the strengths of its premises. 

\vspace{0.1cm}
\noindent \textbf{\textit{A-Equivalence}}: 
$\forall a, b \in \cA$, if i) $\ww(a) = \ww(b)$,  
ii) there exists a bijective function 
$f: \Prem(a) \to \Prem(b)$ where $\forall p \in \Prem(a)$, 
$\delta_{\bG}^{\bS}(p) = \delta_{\bG}^{\bS}(f(p))$,   
then $\delta_{\bG}^{\bS}(a) = \delta_{\bG}^{\bS}(b)$.

\vspace{0.1cm}
The next principle requires that, when two arguments have premises with identical attack profiles, a higher initial weight entails a degree of attack at least as high.

\vspace{0.1cm}
\noindent \textbf{\textit{A-Proportionality}}: $\forall a, b \in \cA$, if  
    i) $\ww(a) \geq \ww(b)$, 
    ii) There exists a bijective function $f: \Prem(a) \to \Prem(b)$ where $\forall p \in \Prem(a)$, 
	$\delta_{\bG}^{\bS}(p) = \delta_{\bG}^{\bS}(f(p))$,   
then $\delta_{\bG}^{\bS}(a) \geq \delta_{\bG}^{\bS}(b)$.

\vspace{0.1cm}

The following principle requires that replacing a premise of an argument with a stronger one cannot decrease the argument strength, all else being equal.

\vspace{0.1cm}
\noindent \textbf{\textit{A-Reinforcement}}: $\forall a, b \in \cA$, if 
    i) $\ww(a) = \ww(b)$,
	ii) $\Prem(a) \setminus \Prem(b) = \{p\}$,    
	iii) $\Prem(b) \setminus \Prem(a) = \{p'\}$,  
	iv) $\delta_{\bG}^{\bS}(p) \geq \delta_{\bG}^{\bS}(p')$,    
then $\delta_{\bG}^{\bS}(a) \geq \delta_{\bG}^{\bS}(b)$.

\vspace{0.1cm}

The next two principles formalize the role of \textbf{inactive premises} in determining argument strength. Unlike inactive attackers, which have no effect on their targets, inactive premises may render an argument inactive. The first principle requires an argument to be inactive whenever all its premises are inactive, regardless of its initial weight, since its claim is supported entirely by those premises.

\noindent \textbf{\textit{Maximal Invalidity}}
$\forall a \in\cA$, if $\forall p \in \Prem(a)$, $\delta_{\bG}^{\bS}(p) = 0$, then $\delta_{\bG}^{\bS}(a)=0$.

The previous property is well suited to analogical arguments, where premises capture similarities. In such settings, the failure of a single premise does not necessarily invalidate the argument as long as other premises remain active \cite{Amgoud20}. However, this behaviour is too permissive for deductive arguments, whose validity requires all premises to hold simultaneously. 
For instance, consider the argument $a_3 = \langle\{p_2, p_3\}, p_2 \wedge p_3\rangle$. If either $p_2$ or $p_3$ is inactive, then $a_3$ must also be inactive, since the conclusion $p_2 \wedge p_3$ no longer holds. The next principle therefore states that any argument with at least one inactive premise is itself inactive.

\noindent \textbf{\textit{Minimal Invalidity}}
$\forall a\in\cA$, if $\exists p \in \Prem(a)$ s.t $\delta_{\bG}^{\bS}(p) = 0$, then $\delta_{\bG}^{\bS}(a)=0$.


\begin{property}\label{p-links}
Any semantics $\bS$ satisfying Minimal Invalidity also satisfies Maximal Invalidity.
\end{property}

The eleven principles are mutually compatible, in that there exists a semantics satisfying them all simultaneously, namely $\bS_2$ defined in Table~\ref{tab:operators}. 

\begin{theorem}\label{th:com}
	The eleven principles are compatible.     
\end{theorem}


\section{Mutually Recursive Semantics}\label{sec:semantics}

We introduce a broad family of semantics for evaluating elements of PAFs; each semantics is defined via two \textit{update} operators and two \textit{aggregation} operators, which are standard tools in the decision-making literature \cite{marcin}. 

\begin{definition}
	Let $\hh: [0,1]^{2} \to [0,1]$. 
	\begin{itemize} 
	\item $\hh$ is an \emph{update operator} if: 
	\begin{itemize}
		\item $\hh(x_1,y) \geq \hh(x_2,y)$  if $x_1 \geq x_2$,  
	    \item $\hh$ is continuous in the second variable. 
	\end{itemize}  
    \item $\hh$ is \emph{Lipschitz-continuous} in its second variable if 
    there exists a constant $L_\hh \geq 0$ such that $\forall x, y_1,y_2 \in [0,1]$,
    $|\hh(x,y_1)-\hh(x,y_2)| \le L_{\hh} |y_1-y_2|$.
	\end{itemize} 
\end{definition}

An update operator takes two numerical inputs, $x$ and $y$, and revises $x$ in light of $y$. It is non-decreasing in its first argument and continuous in its second. Continuity and Lipschitz continuity both express stability with respect to perturbations of the input, but differ in strength. Continuity provides a qualitative guarantee: sufficiently small changes in the input result in sufficiently small changes in the output, without imposing a uniform bound on the rate of variation. Lipschitz continuity provides a stronger, quantitative guarantee by bounding output variations uniformly in terms of input variations over the entire domain. 
These properties play different roles in fixed-point analysis. Continuity, together with suitable compactness and self-mapping conditions, can ensure the existence of fixed points. By contrast, a Lipschitz constant strictly smaller than one can ensure both existence and uniqueness under the assumptions of Banach's theorem.

\begin{definition}
Let  $\h: \bigcup\limits_{n=0}^{+\infty}[0,1]^{n} \to [0,1]$. 
\begin{itemize}
\item $\h$ is an \emph{aggregation operator} if the following hold: 
\begin{itemize}
\item [a)] $\h(0, \ldots, 0) = 0$,    
\item [b)] $\h(x_1, \dots, x_n, y) \leq \h(x_1, \dots, x_n, z)$ if $y \leq z$, 
\item [c)] for every $n \geq 1$ and every permutation $\rho$ of $\{1,\dots,n\}$, $\h(x_1,\dots,x_n) = \h(x_{\rho(1)}, \dots, x_{\rho(n)})$,    
\item [d)] $\h$ is continuous. 
\end{itemize}  
    \item $\h$ is \emph{Lipschitz-continuous} if there exists
    a constant $L_{\h}\geq 0$ such that, for every $n\geq 1$
    and all $\mathbf{x},\mathbf{y}\in[0,1]^n$,
    $|\hh(\mathbf{x})-\h(\mathbf{y})|
    \leq L_{\hh}\|\mathbf{x}-\mathbf{y}\|_\infty$.
\end{itemize}
\end{definition}

The boundary condition (a) ensures that, in extreme cases, aggregation preserves the minimum value. Monotonicity (b) requires that increasing an input cannot decrease the aggregated output. Commutativity (c) guarantees that the aggregation is invariant
under permutations of its inputs. 




\subsection{Evaluation of Premises}\label{sec:prem}

The evaluation of a premise rests on two assumptions: an unattacked premise retains its initial weight, while attacks weaken it according to the strengths of its attackers. This process involves two functions: (i) an aggregation function that combines the strengths of all attackers of the premise, and (ii) an update function that revises the premise’s initial weight in light of the aggregated attack strength. Both functions are required to satisfy additional \textbf{essential} properties. 

\begin{definition}\label{premise-eval}
A \emph{premise-oriented evaluation method} (PoM) is a pair $\langle\f,\g\rangle$ such that:\\
$\f: [0,1]^2 \to [0,1] \qquad \quad 
        \g: \bigcup\limits_{n=0}^{+\infty}[0,1]^{n} \to [0,1] \quad \mbox{ where } $
	\begin{enumerate}
		\item 
		a) $\f$ is an update operator, \\   
		b) $\f(x,y_1) \geq \f(x,y_2)$  if $y_1 \leq y_2$, \\ 
		c) $\f(x,0) = x$. 
		
		\item 
		a) $\g$ is an aggregation operator, \\
		b) $\g(x_1, \dots, x_n) = \g(x_1,\dots,x_n,0)$. 
	\end{enumerate} 
Let $\pm$ be the set of all PoMs. 
\end{definition}

The function $\f$  is increasing in its first argument (1.a), reflecting the intuition that the strength of a premise $p$ grows with its initial weight $\ww(p)$. Conversely, $\f$ is decreasing in its second argument (1.b), capturing the detrimental effect of attacks: as the aggregated strength of attackers increases, the premise progressively loses part of its initial weight. 
When a premise is either unattacked or only targeted by inactive arguments, it preserves its initial weight (1.c), ensuring the absence of any other external influence on premise strength. 

The aggregation operator $\g$ has a neutral element 0 (2.b), capturing the fact that inactive attackers have no effect on a premise. Moreover, when a premise has no attackers, $\g$ returns the minimal value, i.e., $\g()=0$, thereby preventing any unjustified loss of weight.

\subsection{Evaluation of Arguments}\label{sec:arg}

An argument’s strength depends on two components: its \textit{initial weight} and the \textit{strengths of its premises}. Intuitively, stronger premises and a higher initial weight yield a stronger argument. This mechanism is formalized via two functions: the first aggregates the strengths of the premises, while the second combines this aggregated value with the argument’s initial weight to produce the final strength. 

\begin{definition}\label{arg-eval}
An \emph{argument-oriented evaluation method} (AoM) is a pair $\langle\ff,\gp\rangle$ such that:	\\
$  \ff: [0,1]^2 \to [0,1] \qquad \quad 
\gp: \bigcup\limits_{n=0}^{+\infty}[0,1]^{n} \to [0,1] \quad \mbox{ where }$
\vspace{-0.15cm}
	\begin{enumerate}
		\item 
		a) $\ff$ is an update operator, \\  
		b) $\ff(x,y_1) \geq \ff(x,y_2)$ if $y_1 \geq y_2$, \\
		c) $\ff(x,0) = 0$, 
		
		\item $\gp$ is an aggregation operator. 
	\end{enumerate}  
Let $\am$ be the set of AoMs. 
\end{definition}

Unlike $\f$, the function $\ff$ is increasing in its second argument (1.b), reflecting the fact that stronger premises produce a stronger argument. Because premises form the structural core of an argument, they take precedence over its initial weight. In particular, an argument becomes inactive whenever the combined strength of its premises is zero (1.c), whereas it may remain active when its initial weight is zero, provided that its premises collectively have positive strength.

The function $\gp$ differs from $\g$ in two important respects. First, the condition $\gp() = 0$ is unnecessary, since every argument is assumed to have at least one premise. Second, $\gp$ should violate the property $\gp(x_1, \dots, x_n, 0) = \gp(x_1, \dots, x_n)$. Unlike inactive attackers, which have no effect, every premise contributes to the strength of an argument. Consequently, an inactive premise decreases the aggregated strength of the premises and may even render an argument inactive when the semantics satisfies \textit{Minimal Invalidity}. 


\noindent \textbf{Remark:} 
Note that the properties imposed on $\f$ (respectively, $\ff$, $\g$, and $\gp$) are \textbf{independent}, meaning that none of them can be derived from the others. 


\subsection{Recursive Evaluation of Elements}\label{sec:recursive}

We have seen that the strength of an argument is assessed using an argument-oriented method $\langle\ff,\gp\rangle$ and depends on both its initial weight and the combined strength of its premises. Conversely, the strength of a premise is assessed using a premise-oriented method $\langle\f,\g\rangle$ and depends on its initial weight and the aggregated strength of its attackers. Since arguments depend on premises and premises depend on arguments, this circular interdependence naturally motivates semantics that evaluate both types of elements through mutual recursion. 
Formally, let $\langle \cA,\cP,\cS, \cR,\ww\rangle \in \wag$, $p \in \cP$, $a \in \cA$, where $\attp(p) = \{a_1, \ldots, a_n\}$ and $\Prem(a) = \{p_1, \ldots, p_k\}$, the strengths of $a$ and $p$ are defined by:
	\[
	\delta_{\aa}(a) = \ff\Big(\ww(a), \gp(\delta_\p(p_1),\dots,\delta_\p(p_k))\Big),  
	\]
    \[
	\delta_\p(p) = \f\Big(\ww(p), \g(\delta_{\aa}(a_1),\dots,\delta_{\aa}(a_n))\Big).
	\]

We define mutually recursive semantics that formalize the above recursive dependencies in a unified way.

\begin{definition}\label{bi-dim-sem} 
Let $\mbb{E}_1 = \langle\f,\g\rangle \in \pm$ and $\mbb{E}_2 = \langle\ff,\gp\rangle \in \am$. 
A \emph{mutually recursive semantics} is a function $\bS = \la\mbb{E}_1,\mbb{E}_2\ra$ mapping any 
$\bHcomp$ to  $\delta_{\bG}^{\bS}: \cA \cup \cP \rightarrow [0,1]$ such that $\forall x \in \cA \cup \cP$, 
\begin{equation*}
\delta_{\bG}^{\bS}(x) = \left\{\begin{array}{l}
\f\Bigg(\ww(x), \g\bigg(\delta_{\bG}^{\bS}(a_1), \dots, \delta_{\bG}^{\bS}(a_n)\bigg)\Bigg)   \mbox{ if } x \in \cP, \\
\  
\\
\ff\Bigg(\ww(x), \gp\bigg(\delta_{\bG}^{\bS}(p_1), \dots, \delta_{\bG}^{\bS}(p_k)\bigg)\Bigg)  \mbox{ if } x \in \cA. \\
\end{array}\right.
\end{equation*}
$\{a_1, \ldots, a_n\} = \attp(x)$ and $\{p_1, \ldots, p_k\} = \Prem(x)$. 
We say that $\bS$ is \emph{based} on $\la\mbb{E}_1,\mbb{E}_2\ra$.
\end{definition}

The evaluation of a PAF amounts to solving a system of \(|\cA|+|\cP|\) equations, with one equation for each argument and each premise. We show that this system admits at least one solution, thereby establishing the existence of mutually recursive semantics for PAFs. 

\begin{theorem}\label{thm:existence} 
$\forall \mbb{E}_1 \in \pm$ and $\forall \mbb{E}_2 \in \am$, there exists a mutually recursive semantics $\bS$ that is based on $\la\mbb{E}_1,\mbb{E}_2\ra$. 
\end{theorem}

When a PAF is acyclic, the solution of its corresponding system of equations is unique. 

\begin{theorem}\label{thm:acyclic} 
If $\forall \bG \in \wag$, $\bG$ is acyclic, then 
for every $\mbb{E}_1 \in \pm$ and every $\mbb{E}_2 \in \am$, there exists a unique mutually recursive semantics $\bS$ based on $\la\mbb{E}_1,\mbb{E}_2\ra$. 
\end{theorem}

In most argumentation systems, the underlying graphs may contain cycles. In such cases, certain choices of evaluation methods $\langle \mathbb{E}_1, \mathbb{E}_2 \rangle$ may lead to multiple solutions to the system of equations induced by a PAF. We identify a broad class of method pairs that guarantee the uniqueness of the solution. More precisely, we establish that, under suitable conditions on the aggregation and update operators, the associated system of equations admits a unique solution. The key idea is to impose Lipschitz continuity on both types of operators, thereby bounding their sensitivity to variations in their inputs. These bounds allow us to establish a \textit{contraction} condition that guarantees uniqueness.

\begin{definition}\label{def:uniqueness}
Let $\emm$ be the set of all pairs $\la\mbb{E}_1,\mbb{E}_2\ra$, 
$\mbb{E}_1 = \langle\f,\g\rangle \in \pm$ and $\mbb{E}_2 = \langle\ff,\gp\rangle \in \am$, such that:  
\begin{itemize}
\item $\f, \ff$ are Lipschitz-continuous in their second variable with constants $L_\f, L_{\ff}$, 
\item $\g, \gp$ are Lipschitz-continuous with constants $L_\g, L_{\gp}$, 
\item $L_\f L_{\ff} L_\g L_{\gp} < 1$.            
\end{itemize}
\end{definition}

The next result establishes uniqueness, a property of central importance, and  characterizes a class of mutually recursive semantics applicable to both \textbf{acyclic} and \textbf{cyclic} PAFs. 

\begin{theorem}\label{th:uniqueness}
	For every $\la\mbb{E}_1,\mbb{E}_2\ra \in \emm$,   
	there exists a unique mutually recursive semantics $\bS=\la\mbb{E}_1,\mbb{E}_2\ra$.
\end{theorem}

\begin{table*}
	\centering
	\begin{tabular}{c|c|c|c|c}
	\toprule
     $\bS$      &  $\f(x,y)$             & $\g(x_1, \ldots, x_n)$  &   $\ff(x,y)$                        &  $\gp(x_1, \ldots, x_n)$  \\\hline
        
	$\bS_1$     &	$\min(x, 1- y)$     & $\max_{i=1}^n x_i$   &   $\min(x,y)$   &  $\alpha \frac{\sum x_i}{n}$, $\alpha \in (0,1)$       \\\hline

    $\bS_2$ &    $\min(x, 1- y)$         & $\max_{i=1}^n x_i$ &  $\alpha xy$, $\alpha \in (0,\frac{1}{2}) $   & $\min x_i$  \\ 

	\bottomrule

    $\bS_3$     &	$\min(x, 1- y)$     & $\max_{i=1}^n x_i$   &   $xy$   &  $\min x_i$       \\
    \bottomrule
	\end{tabular}
	\caption{Semantics $\bS_1, \bS_2$ and $\bS_3$.}
	\label{tab:operators}
\end{table*}

We now study the \textbf{formal guarantees} of mutually recursive semantics. The first result establishes a locality property: the strength of any element can be computed solely from the dependency framework it induces (Def.~\ref{dep}). In the  example, the strength of $a_1$ in $\bG$ is completely determined by the sub-PAF $\bG_{a_1}$, without reference to the remainder of the PAF.

\begin{theorem}\label{th:locality}
Let $\bS \in \emm$ and $\bHcomp$.   
For any $x \in \cA \cup \cP$, $\delta_{\bG}^{\bS}(x)$ = $\delta_{\bG_x}^{\bS}(x)$.
\end{theorem}

A second property establishes that a premise’s strength never exceeds its initial weight, which is natural since attacks are 
intended to reduce the quality of a premise as captured by its initial weight. 
Moreover, when $\gp$ is \textit{idempotent}, the aggregated strength of an argument’s premises lies between the minimum and 
maximum premise strengths. This ensures that the aggregation neither inflates beyond the strongest premise nor collapses 
below the weakest one.

\begin{theorem}\label{th:boundary}
Let $\bS = \la\mbb{E}_1,\mbb{E}_2\ra \in \emm$, where $\mbb{E}_1 = \la\f,\g\ra$ and $\mbb{E}_2 = \la\ff,\gp\ra$, 
and $\bHcomp$.        
\begin{itemize}
    \item For any $p \in \cP$, $\delta_{\bG}^{\bS}(p) \in [0,\ww(p)]$.
    \item If $\forall x \in [0,1], \gp(x, \ldots, x) = x$, then for any $a \in \cA$,  
    $$\min_{1\le i \le k} \delta_{\bG}^{\bS}(p_i) \le \gp(\delta_{\bG}^{\bS}(p_1),\ldots \delta_{\bG}^{\bS}(p_k))  \le \max_{1\le i \le k} \ww(p_i),$$
    where $\Prem(x) = \{p_1, \ldots, p_k\}$, 
\end{itemize}
\end{theorem}

The third property ensures that \textbf{all} the novel mutually recursive semantics in $\emm$ are sound with respect to the normative rules specified by the principles introduced in the previous section. In particular, the proposed semantics satisfy all ten mandatory principles unconditionally.

\begin{theorem}\label{th:axioms}
Each semantics $\bS \in \emm$ satisfies  P-Equivalence, Maximality, Neutrality, Weakening, 
P-Proportionality, P-Reinforcement, A-Equivalence, A-Proportionality, A-Reinforcement, and Maximal-Invalidity.  
\end{theorem}

The set $\emm$ encompasses a broad class of semantics, parameterized by different aggregation and update functions. However, not all its instances necessarily satisfy the optional Minimal Invalidity principle. We therefore identify a subclass of semantics that guarantees this property.


\begin{theorem}\label{th:axiomsbis}
Let $\bS \in \emm$, with $\bS = \la \la\f,\g\ra, \la\ff,\gp\ra\ra$. 
If $\forall x_1, \ldots, x_n \in [0,1]$, $\gp(x_1, \ldots, x_n) = 0$ whenever 
$\min\limits_{1 \leq i \leq n} x_i = 0$, then $\bS$ satisfies Minimal Invalidity.  
\end{theorem}




\section{Complexity Analysis}\label{sec:complexity}

The next result establishes that, under any mutually recursive semantics in $\emm$, the strengths of elements in a PAF are obtained as the limit of an iterative process.

\begin{theorem}\label{th:convergence}
Let $\bS = \la\mbb{E}_1, \mbb{E}_2\ra \in \emm$, where 
$\mbb{E}_1 = \langle\f,\g\rangle$ and $\mbb{E}_2 = \langle\ff,\gp\rangle$, $\bHcomp$ and $x \in \cA \cup \cP$.  
We define the sequence $\{\sigma(x)^{(n)}\}_{n=1}^{+\infty}$  in the following way:
\begin{itemize}
	\item  $\sigma(x)^{1}=\ww(x)$.
	
	\item  $\sigma(x)^{n+1}$ = $\f\big(\ww(x), \g(\sigma(a_1)^{n}, \dots, \sigma(a_n)^{n})\big)$, if $x \in \cP$.

	\item  $\sigma(x)^{n+1}$ = $\ff\big(\ww(x), \gp(\sigma(p_1)^{n}, \dots, \sigma(p_k)^{n})\big)$, if $x \in \cA$.
\end{itemize}
$\{a_1, \ldots, a_n\} = \attp(x)$ and $\{p_1, \ldots, p_k\} = \Prem(x)$.  \\
The following properties hold:
\begin{itemize}
	\item The sequence $\{\sigma(x)^{n}\}_{n=1}^{+\infty}$  converges. 
	\item  $\lim\limits_{n\to +\infty}\sigma(x)^{n} = \delta_{\bG}^{\bS}(x).$
\end{itemize}
\end{theorem}

We now show that computing the mutually recursive semantic scores to any desired precision $\epsilon > 0$ 
can be done in polynomial time in the size of the PAF, provided that the functions  
$\f,\g,\ff,\gp$ can themselves be evaluated in polynomial time. Most classical aggregation functions—such as sum, product, average, max, and min—satisfy this property. 

\begin{theorem}
\label{complexity}
Let $\bS = \la\la\f, \g\ra, \la\ff, \gp\ra\ra \in \emm$  such that 
$\f, \g, \ff, \gp$ can be evaluated in polynomial time in the number of their inputs. Let $\bG = \langle \cA, \cP, \cS, \cR, \ww \rangle \in \wag$ 
with $n = |\cA| + |\cP|$ and  $d_{\max} = \max(|\cA|, |\cP|)$. 
\noindent For any desired precision $\varepsilon > 0$, the computational complexity of computing $\bS$ is  
$O\big(n \cdot d_{\max} \cdot \log(1/\varepsilon)\big)$. 
\end{theorem}

This result is particularly strong when contrasted with extension semantics \cite{Dung95}. For instance, checking whether an argument belongs to all extensions is co-NP-complete under stable semantics 
and $\Pi_2^p$-complete under preferred semantics \cite{dunne}.
\section{Examples of Semantics}\label{sec:sem}

The semantics family defined in the previous section is highly expressive, accommodating different types of arguments and various interpretations of premise weights, including \textit{certainty} and  \textit{importance}.  To illustrate this expressiveness, we consider two representative instances, $\bS_1$ and $\bS_2$, defined in Table~\ref{tab:operators}. Both share the same premise evaluation mechanism but differ in their argument assessment strategies. Specifically, $\bS_1$ relies on averaging to aggregate criterion importance, whereas $\bS_2$ adopts the weakest-link principle, which is particularly suited to modeling uncertainty.
 
\begin{theorem}\label{th:instances}
It holds that $\bS_1, \bS_2 \in \emm$. 	
\end{theorem}

\begin{corollary}
$\bS_1$ satisfies all the principles except for Minimal Invalidity, whereas $\bS_2$ satisfies them all. 
\end{corollary}

Note that Minimal Invalidity is unsuitable when initial weights encode criterion importance, as weaker criteria may be compensated by stronger ones \cite{fargier}.

\begin{exs}{ex1}
Let us take $\alpha = 0.5$ for  $\bS_1$ and $\alpha = 0.4$ for  $\bS_2$. 
The computed values are given below: 

\centering
\begin{tabular}{@{}c|c|c|c|c|c|c@{}}
\hline
        & $p_1$   &  $p_2$  & $p_3$   & $a_1$   & $a_2$   & $a_3$  \\\hline 
$\bS_1$ & 0.66    & 0.66    & 0.90    & 0.33    & 0.33    & 0.39   \\
$\bS_2$ & 0.71    & 0.71    & 0.90    & 0.28    & 0.28    & 0.17 \\
\hline
\end{tabular}
\end{exs}



Note that both semantics $\bS_1$ and $\bS_2$ rely on a factor $\alpha$ that attenuates argument strength. While this may initially appear debatable, it is essential to guarantee convergence: at least one of the associated Lipschitz constants must be strictly less than one. This attenuation is therefore not a limitation of the semantics themselves, but a necessary trade-off for handling cyclic graphs. Since a semantics is expected to apply to any PAF, it must in particular properly handle cycles.


\paragraph{Case of acyclic graphs.} Assume that all PAFs in $\wag$ are acyclic. Under this assumption, Theorem~\ref{thm:acyclic} guarantees that any pair of evaluation methods from $\pm$ and $\am$ defines a well-behaved semantics. The restrictive conditions of Definition~\ref{def:uniqueness} are no longer needed, thereby enlarging the class of admissible update and aggregation functions, including those used in $\bS_3$ in Table~\ref{tab:operators}.
 
\begin{example}\label{ex2}	
Consider the acyclic PAF $\bG'$ depicted below:

\begin{center}
\begin{minipage}{0.45\linewidth}
	\begin{tikzpicture}[
	node distance=0.3cm and 0.5cm,
	every node/.style={align=center, minimum width=0.6cm, minimum height=0.8cm},
	->, >=stealth
	]
	
	\node (p1) [draw, circle, fill=orange!25,label=above:{$0.8$}] {$p_1$};
	\node (a1) [rounded corners, fill=blue!20, right=of p1,label=above:{$1.0$}] {$a_1$};
	\node (p3) [draw, circle, fill=orange!20, right=of a1,label=above:{$0.9$}] {$p_3$};
	\node (p2) [draw, circle, fill=orange!25, below=of a1,label=below:{$1.0$}] {$p_2$};
	\node (a2) [rounded corners, fill=blue!20, left=of p2,label=below:{$1.0$}] {$a_2$};
	\node (a3) [rounded corners, fill=blue!20, below=of p3,label=below:{$0.6$}] {$a_3$};
	
	\draw (p1) -> (a1) node[midway, above, draw=none] {};
	\draw (p2) -> (a2) node[midway, below, draw=none] {};
	\draw (a2) -> (p1) node[midway, left, draw=none] {};
	\draw (p2) -> (a3) node[midway, left, draw=none] {};
	\draw (p3) -> (a3) node[midway, left, draw=none] {};
	\end{tikzpicture}	
\end{minipage}    
\begin{minipage}{0.5\linewidth}
     \begin{itemize}
    \item [] \quad $\delta(p_1) = \delta(a_1) = 0.00$
    \item [] \quad $\delta(p_2) = \delta(a_2) = 1.00$  
    \item [] \quad $\delta(p_3) = 0.90$ 
    \item [] \quad $\delta(a_3) = 0.54$
     \end{itemize}            
\end{minipage}
\end{center}

Note that the argument $a_1$ is inactive because its premise $p_1$ is annihilated by the attack from $a_2$. 
\end{example}

\section{Related Work}\label{sec:relwork}

\paragraph{PAFs vs Bipolar Frameworks (BAFs).} 

PAFs are similar to BAFs in that they include positive and negative relations, but differ in two key respects. 
First, BAFs are homogeneous graphs, whereas PAFs are \textit{bipartite}, separating premises and arguments with no intra-class links. 
Second, support is \textit{external} in BAFs, merely reinforcing arguments, while in PAFs it is \textit{constitutive} and part of the argument itself. A natural question is: \textit{Can BAF semantics handle PAFs?}

\noindent Existing BAF semantics rely on the \textit{neutrality} and \textit{monotonicity} principles \cite{AmgoudB18}, both unsuitable for PAFs. Neutrality implies inactive support has no effect, which is counter-intuitive in PAFs (e.g., a premise with strength 0 should collapse its deductive argument). It is incompatible with Minimal/Maximal Invalidity. 
Monotonicity states that more support strengthens arguments, but this is inappropriate when support is constitutive; for deductive arguments \cite{BH01}, e.g., $a = \langle\{p_1\},p_1\rangle$ and $b = \langle\{p_1,p_2\},p_1 \wedge p_2\rangle$, it would wrongly imply $b$ is stronger than $a$ simply due to having more premises.

\paragraph{Hybrid Semantics} combine different evaluation strategies for argument types \cite{AHLS26} or for arguments and attacks \cite{AmgoudDL24}. These approaches follow the classical process by first translating weights and attacks to the argument level.



\paragraph{Statement Graphs (SGs)} were introduced in \cite{JedwabnyCB20,HechamBC18} for reasoning with first-order knowledge bases. Nodes represent statements, which are rules whose bodies are conjunctions of literals (premises) and whose heads are atoms (conclusions). Statements may support and attack each other, and are evaluated using bipolar gradual semantics.

Our work differs in two key respects. First, we reason about abstract entities 
rather than logical formulas. Second, SG semantics rely on properties tailored to deductive statements, such as \emph{provability}, which requires every premise of a statement be supported to be active. This requirement is too strong for arguments. For example, the argument 
$\langle\{x\},x\rangle$ built from the knowledge base $\Sigma=\{x\}$ has no supporters; provability would assign it strength 0, 
thus preventing the inference of $x$, even though $\Sigma$ is consistent.

More recently, \cite{Rago25} generalized SGs by assigning initial weights to nodes and proposing an abstract framework for evaluating nodes in SGs. 
However, support and attack relations remain specific and graphs are acyclic. By contrast, PAFs assign weights to both premises and  
arguments, abstract away from application-specific relations, and allow both cyclic and acyclic graphs. However, 
unlike SGs, PAFs do not include support relations.
The authors in \cite{Rapberger} use gradual semantics to evaluate interacting assumptions. 

Some works on structured argumentation, such as \cite{Spaans21}, define semantics that evaluate arguments without explicitly assessing premises. Likewise, \cite{Prakken24} considers the number of possible attack points, but premises remain unevaluated. 

\section{Conclusion}\label{sec:concl}

We introduced a weighted argumentation formalism in which attacks target premises and argument strength is derived from the strengths of its premises. By evaluating attack effects at the premise level, the formalism avoids the shortcomings of existing semantics. We proposed a large 
class of \textbf{tractable} gradual semantics for jointly evaluating premises and arguments, identified principles that such semantics should satisfy, and established conditions guaranteeing well-defined evaluations in both cyclic and acyclic graphs.  
Future work includes exploring broader classes of semantics beyond contractive functions, extending PAFs with support relations, and investigating the relationships between premise evaluation and the contribution of individual premises 
to conflicts as in \cite{straber}.

\section{Appendix: Proofs}

We recall some key mathematical notions and results essential to our subsequent proofs.

\begin{definition}[Contraction]
	Let $(X,d)$ be a metric space. A function $F : X \to X$ is a \emph{contraction} if $\exists k \in [0,1)$ such that:
	\[
	\forall x,y \in X, \qquad d\bigl(F(x), F(y)\bigr) \leq k \, d(x,y).
	\]
\end{definition}

\begin{paragraph}{Brouwer Fixed Point Theorem}\label{brouwer}
	Let $X \subseteq \mathbb{R}^n$ be a non-empty, compact, and convex set, and let
	$F : X \to X$ be a continuous function.
	Then, there exists at least one point $x^\ast \in X$ such that
	$F(x^\ast) = x^\ast$.
\end{paragraph}


\vspace{0.1cm}
\begin{paragraph}{Banach Fixed-Point Theorem \cite{banach}.}
	Let $(X,d)$ be a complete metric space and $F : X \to X$ a contraction. Then:
	\begin{enumerate}
		\item $F$ has a unique fixed point $x^\ast \in X$, i.e., $F(x^\ast) = x^\ast$;
		\item for any initial element $x_0 \in X$, the sequence $(x_n)_{n \in \mathbb{N}}$ defined by
		$x_{n+1} = F(x_n)$ converges to $x^\ast$.
	\end{enumerate}
\end{paragraph}


\subsection{Proofs of Properties}\label{sec:properties}

\begin{property}\label{p-links}
Any semantics $\bS$ satisfying Minimal Invalidity also satisfies Maximal Invalidity.
\end{property}

\begin{proof}
Let $\bS$ be a semantics that satisfies Minimal Invalidity and $\bHcomp$. 
Assume $a \in \cA$ such that $\forall p \in \Prem(a)$, $\delta_{\bG}^{\bS}(p) = 0$. 
By assumption, $\Prem(a) \neq \emptyset$, so some $\exists p* \in \Prem(a)$ and $\delta_{\bG}^{\bS}(p*) = 0$. 
From  Minimal Invalidity, $\delta_{\bG}^{\bS}(a) = 0$. 
\end{proof}

\begin{property}\label{propy:x=0}
	Let $\f : [0,1]^2 \to [0,1]$ satisfy the following properties:
	\begin{enumerate}
		\item[(a)] $\f(x_1,y) > \f(x_2,y)$ whenever $x_1 > x_2$;
		\item[(b)] $\f(x,y_1) > \f(x,y_2)$ whenever $y_1 < y_2$ and $x \neq 0$;
		\item[(c)] $\f(x,0) = x$.
		\item[(d)] $\f$ is continuous. 
	\end{enumerate}
	For all $y \in [0,1]$, $\f(0,y) = 0$.
\end{property}

\begin{proof}
Fix an arbitrary $y \in [0,1]$. 

By property (a), for every $x>0$,
\[
\f(0,y) < \f(x,y).
\]

By property (c) and monotonicity, for every $x>0$,
\[
\f(x,y) \leq \f(x,0) = x.
\]

Combining these inequalities, we get
\[
0 \leq \f(0,y) < x \quad \text{for all } x>0.
\]

Letting $x \to 0^+$ and using the continuity of $\f$, we obtain
\[
\f(0,y) \leq \lim_{x \to 0^+} x = 0.
\]

Since $\f$ takes values in $[0,1]$, it follows that
\[
\f(0,y) = 0.
\]

As $y$ was arbitrary, the conclusion holds for all $y \in [0,1]$.
\end{proof}

\begin{property}\label{propy:g}
Let $\h : [0,1]^n \to [0,1]$ be an aggregation operator such that 
$\forall (x_1, \dots, x_n) \in [0,1]^n$, $$\h(x_1, \dots, x_n) = \h(x_1,\dots,x_n,0).$$
The following properties hold:
\begin{itemize}
\item $\h() = \h(0) = \h(0, \ldots, 0) = 0$.
\item $\h(x_1, \ldots, x_n, y_1,\ldots, y_k) \geq \h(x_1, \ldots, x_n).$
\item $\h(x_1, \ldots, x_n) \geq \h(0).$
\end{itemize}
\end{property}

\begin{proof}{}
Let $\h : [0,1]^n \to [0,1]$ be such that 
$\forall (x_1, \dots, x_n) \in [0,1]^n$, $\h(x_1, \dots, x_n) = \h(x_1,\dots,x_n,0)$ (P). 

$\blacktriangleright$ From assumption (P), 
$\h() = \h(0) = \h(0,0) = \ldots = \h(0, \ldots, 0)$. 
Since $\h$ is an aggregation operator, then $\h(0, \ldots, 0) =0$, so 
$\h() = 0$.

$\blacktriangleright$ 
Let $(x_1, \ldots, x_n,y_1,\ldots, y_k) \in [0,1]^{n+k}$. 
From Monotonicity of $\h$, $\h(x_1, \ldots, x_n, y_1) \geq \h(x_1, \ldots, x_n, 0)$ (since $y \geq 0$).
Since 0 is a neutral element, then $\h(x_1, \ldots, x_n, 0) = \h(x_1, \ldots, x_n)$, then:  
$$\h(x_1, \ldots, x_n, y_1) \geq \h(x_1, \ldots, x_n).$$ 
Following the same reasoning, we show that: 
$$\h(x_1, \ldots, x_n, y_1, y_2) \geq \h(x_1, \ldots, x_n, y_1)$$
$$\vdots$$
$$\h(x_1, \ldots, x_n, y_1, \ldots, y_k) \geq \h(x_1, \ldots, x_n, y_1, \ldots, y_{k-1}).$$
By transitivity, we get the inequality: 
$$\h(x_1, \ldots, x_n, y_1, \ldots, y_k) \geq \h(x_1, \ldots, x_n).$$

$\blacktriangleright$ We have shown above that 
$\h(x_1, \ldots, x_n) \geq \h(x_1, \ldots, x_{n-1}) \geq \h(x_1, \ldots, x_{n-2}) \geq \ldots \geq \h(x_1)$. Since $x_1 \geq 0$, then from Monotonicity, $\h(x_1) \geq \h(0)$.
By transitivity, we get the inequality: 
$$\h(x_1, \ldots, x_n) \geq \h(0).$$

\end{proof}

\begin{property}
\label{lem:gp_bounds}
Let $\h : \bigcup\limits_{n=0}^{+\infty} [0,1]^n \to [0,1]$ 
be an aggregation operator such that $\h(x,\ldots, x) = x$, $\forall x\in[0,1]$.
Then, $\forall n\ge 1$ and $\forall (x_1,\dots,x_n) \in [0,1]^n$, we have: 
\[
\min_{1\le i \le n} x_i \;\le\; \h(x_1,\dots,x_n) \;\le\; \max_{1\le i \le n} x_i.
\]
\end{property}

\begin{proof}
Let $m := \min_{1\le i \le n} x_i$ and $M := \max_{1\le i \le n} x_i$.

\begin{itemize}
\item \textit{Lower bound.} \\
By definition, $m \le x_i$ for all $i$. From monotonicity of $\h$, we get:
\[
\h(m,\dots,m) \le \h(x_1,\dots,x_n).
\]
By the assumption $\h(m,\dots,m) = m$, we get:  
\[
m \le \h(x_1,\dots,x_n).
\]

\item \textit{Upper bound.} \\
For all $i$, $x_i \le M$ and monotonicity gives:
\[
\h(x_1,\dots,x_n) \le \h(M,\dots,M).
\]
Hence, 
Therefore,
\[
\h(x_1,\dots,x_n) \le M.
\]

\item
From the lower and upper bounds, we obtain: 
\[
\min_{1\le i \le n} x_i \;\le\; \h(x_1,\dots,x_n) \;\le\; \max_{1\le i \le n} x_i.
\]
\end{itemize}
\end{proof}

\begin{property}\label{prop:even_cycles}
Every $\bG \in \wag$ is bipartite, and therefore contains no cycles of odd length. 
\end{property}

\begin{proof}
Let $\bHcomp$. Note that $\bG$ is a \textbf{bipartite} directed graph $(V,E)$ with partition $(\cP, \cA)$. Indeed, 

\begin{itemize}
  \item $V = \cA \cup \cP$ with $\cA \cap \cP = \emptyset$, 
  \item $E \subseteq V \times V$, with the property that edges only exist between nodes of different types:
    \[
      (x,y) \in E \implies (x \in \cA \wedge y \in \cP) \text{ or } (x \in \cP \wedge y \in \cA).
    \]
  \item There are no edges within $\cA$ and no edges within $\cP$.
\end{itemize}

Assume now the following cycle $C$ in $\bG$:
\[
C = x_0 \to x_1 \to x_2 \to \dots \to x_{k-1} \to x_k = x_0
\]
where $x_i \in V$ for $i=0,\dots,k-1$, and $k \ge 1$ is the number of edges in the cycle.

\begin{itemize}
\item 
We prove by induction on the index $i$ that nodes along the cycle alternate types.
\begin{itemize}
\item Base case: $x_0 \in \cP$ (without loss of generality).  
\item Step: Assume $x_i \in \cP$. Then, by the bipartite property of $E$, the edge $(x_i, x_{i+1}) \in E$ implies $x_{i+1} \in \cA$.  
Similarly, if $x_i \in \cA$, then $x_{i+1} \in \cP$.
\end{itemize}
By induction, this property holds $\forall i = 0,1,\dots,k-1$.

\item 
Suppose $x_0 \in \cP$. Then, from above:

\[
x_0 \in \cP, x_1 \in \cA, x_2 \in \cP, x_3 \in \cA, \dots
\]

- To return to $x_k = x_0 \in \cP$, the number of steps $k$ must be even; otherwise $x_k \in \cA$ and cannot equal $x_0 \in \cP$.  

- The same argument holds if $x_0 \in \cA$.
\end{itemize}
Hence, any directed cycle $C$ in $\bG$ has even length.
\end{proof}



\subsection{Proofs of Lemmas} 

To establish Theorems~\ref{th:uniqueness} and~\ref{th:convergence}, we first introduce an equivalent formulation of mutually recursive semantics. In this view, a semantics is characterized as an operator that transforms a valuation--an assignment of values to all premises and arguments--into another valuation. 

\vspace{0.1cm}
\noindent \textbf{Notation:} For two arbitrary sets $X, Y$, the notation $X^Y$ stands for the set of all functions 
$\sigma: Y \to X$. 

\begin{definition}\label{def:Phi}
Let $\bS = \la\mbb{E}_1, \mbb{E}_2\ra \in \emm$, with 
$\mbb{E}_1 = \la\f,\g\ra$ and $\mbb{E}_2 = \la\ff,\gp\ra$.     
Let $\bG = \langle \cA, \cP,\cS, \cR,\ww \rangle \in \wag$. 
The \emph{semantics operator} associated with $\bS$ is the function:   
$$\Phi :  [0,1]^{\cA \cup \cP} \to  [0,1]^{\cA \cup \cP}$$ such that for any 
$v \in  [0,1]^{\cA \cup \cP}$, 
\[
\Phi(v)(x) =
\begin{cases}
\f\big(\ww(x), \g(v(a_1),\dots,v(a_n))\big)   & \mbox{ if } x \in \cP,\\
\ff\big(\ww(x), \gp(v(p_1),\dots,v(p_k))\big) & \mbox{ if } x \in \cA, 
\end{cases}
\]
where $\attp(p)=\{a_1,\ldots,a_n\}$ and $\Prem(a)=\{p_1,\ldots,p_k\}$. 
\end{definition}


\begin{lemma}[Completeness]\label{completeness}
Let $X = [0,1]^n$, with $n \geq 1$, be equipped with the metric induced by the supremum norm
\[
\|\xx\|_\infty = \max_{1 \leq i \leq n} |x_i|, \quad \text{ where } \xx = (x_1,\dots,x_n) \in X.
\]
Then, $(X, \|\cdot\|_\infty)$ is a complete metric space.
\end{lemma}

\begin{proof}
It is a known fact that $\mathbb{R}^n$ with the $\|\cdot\|_\infty$ norm is a complete metric space (since all norms on $\mathbb{R}^n$ are equivalent, and $\mathbb{R}^n$ with the usual Euclidean metric is complete). 

Besides, $X$ is isomorphic to the hypercube $[0,1]^n \subseteq \mathbb{R}^n$ for some $n$. 
The interval $[0,1]$ is closed in $\mathbb{R}$ and finite product of closed sets is closed in 
$\mathbb{R}^n$. 
In topology, any closed subset of a complete metric space is complete in the induced metric. 
Since $\mathbb{R}^n$ is complete (in $\|\cdot\|_\infty$) and $X$ is closed, then $X$ is complete.
\end{proof}


\begin{lemma}[Well-definedness]\label{well-defined}
	The function $\Phi$ is well-defined 
    (i.e., it maps $[0,1]^{\cA \cup \cP}$ into itself).
\end{lemma}
\begin{proof}
	By definition, $\f,\ff : [0,1]^2 \to [0,1]$ and
	$\g,\gp : \bigcup\limits_{n \geq 0} [0,1]^n \to [0,1]$.
	Hence, for any $v \in [0,1]^{\cA \cup \cP}$ and any $x \in \cA \cup \cP$,
	$\Phi(v)(x) \in [0,1]$, showing that $\Phi(v) \in [0,1]^{\cA \cup \cP}$.
\end{proof}


\begin{lemma}[Continuity]\label{continuity}
	The function $\Phi$ is continuous.
\end{lemma}

\begin{proof}
	Let $x \in \cA \cup \cP$.
	
	\begin{itemize}
		\item If $x = p \in \cP$, then $\Phi(v)(p)$ is obtained by composing:
		\[
		v \mapsto (v(a_1),\ldots,v(a_n))
		\mapsto \g(v(a_1),\ldots,v(a_n))
		\mapsto \f(\ww(p), \cdot).
		\]
		The projection map is continuous, $\g$ is continuous by assumption,
		and $\f$ is continuous in its second argument. Hence $\Phi(\cdot)(p)$
		is continuous.
		
		\item If $x = a \in \cA$, the same reasoning applies using $\gp$ and $\ff$.
	\end{itemize}
	
	Since $\Phi$ is continuous on each coordinate and $\cA \cup \cP$ is finite,
	$\Phi$ is continuous on $[0,1]^{\cA \cup \cP}$.
\end{proof}


\begin{lemma}[Contraction]\label{contraction}
For any $\bS = \la\la\f,\g\ra, \la\ff,\gp\ra\ra \in \emm$ whose semantics operator is  $\Phi$, 
for any $\bG = \langle \cA, \cP,\cS, \cR,\ww \rangle \in \wag$, 
the operator $\Phi^2=\Phi\circ\Phi$ is a  contraction on $[0,1]^{\cA \cup \cP}$.
\end{lemma}

\begin{proof}
Let $\bS = \la\la\f,\g\ra, \la\ff,\gp\ra\ra \in \emm$.  
Then, the following properties hold: 
\begin{itemize}
\item $\f, \ff$ are Lipschitz-continuous in their second variable with constants 
      $L_\f, L_{\ff}$, 
\item $\g, \gp$ are Lipschitz-continuous (on all variables) with constants $L_\g, L_{\gp}$, 
\item $L_\f \times L_{\ff} \times L_\g \times L_{\gp}  < 1$. 
\end{itemize}
Let $\bG = \langle \cA, \cP,\cS, \cR,\ww \rangle \in \wag$.   

Let us equip the space $[0,1]^{\cA \cup \cP}$ with the supremum norm $\|\cdot\|_\infty$.

From Property~\ref{prop:even_cycles}, $\bG$ is bipartite, then the function 
$\Phi$ decomposes as
\[
\Phi(v_\cP,v_\cA) = (\Phi_\cP(v_\cA),\Phi_\cA(v_\cP)),
\]
where $\Phi_\cP$ updates premises from arguments and $\Phi_\cA$ updates arguments from premises.

Let $v,w\in [0,1]^{\cA \cup \cP}$. We first estimate the effect of $\Phi$ on premises $p \in \cP$, with 
$\attp(p) = \{a_1, \ldots, a_n\}$. Since $\f$ is Lipschitz continuous with constant $L_\f$, we have:
\[
|\Phi(v)(p)-\Phi(w)(p)|
\le\]
\[
L_{\f}\,
\big|
\g(v(a_1),\dots,v(a_n))
-
\g(w(a_1),\dots,w(a_n))
\big|\]

\noindent Since $\g$ si Lipschitz continuous with constant $L_\g$, we have:
\[
\big|
\g(v(a_1),\dots,v(a_n))
-
\g(w(a_1),\dots,w(a_n))
\big|
\le
L_{\g}\,\|v-w\|_\infty.
\]
Then, 
\[
|\Phi(v)(p)-\Phi(w)(p)| \le L_{\f} L_{\g}\,\|v-w\|_\infty.
\]

\noindent Taking the supremum over all $p\in\cP$ yields:
\[
\|\Phi(v)-\Phi(w)\|_{\infty,\cP}
\le
L_{\f}L_{\g}\,\|v-w\|_\infty.
\]

\noindent Similarly, for arguments $a \in \cA$, we get:
\[
|\Phi(v)(a)-\Phi(w)(a)|
\le
L_{\ff}L_{\gp}\,\|v-w\|_\infty,
\]
and hence
\[
\|\Phi(v)-\Phi(w)\|_{\infty,\cA}
\le
L_{\ff}L_{\gp}\,\|v-w\|_\infty.
\]

\noindent Applying $\Phi$ a second time, and using the bipartite structure, we obtain:
\[
\|\Phi^2(v)-\Phi^2(w)\|_\infty
\le
L_{\f}L_{\g}L_{\ff}L_{\gp}\,\|v-w\|_\infty.
\]

\noindent By assumption, $L_{\f}L_{\g}L_{\ff}L_{\gp}<1$, hence $\Phi^2$ is a contraction on $[0,1]^{\cA \cup \cP}$.
\end{proof}

\begin{lemma}[Convergence]\label{lemma:convergence}
Let $\bS = \la\la\f,\g\ra, \la\ff,\gp\ra\ra \in \emm$,  $\Phi$ its semantics operator, and    
$\bG = \langle \cA, \cP,\cS, \cR,\ww \rangle \in \wag$. 

\begin{enumerate}
\item The operator $\Phi$ admits a unique fixed point $v^\ast\in [0,1]^{\cA \cup \cP}$.
\item For any initial valuation $v^{(0)}\in [0,1]^{\cA \cup \cP}$, the sequence
\[
v^{(k+1)}=\Phi(v^{(k)})
\]
converges uniformly to $v^\ast$. 
\end{enumerate}
\end{lemma}

\begin{proof}
Let $\bS = \la\la\f,\g\ra, \la\ff,\gp\ra\ra \in \emm$ and $\Phi$ its semantics operator. 

From Lemma~\ref{completeness}, $([0,1]^n, \|\cdot\|_\infty)$ is a complete metric space.

From Lemma~\ref{well-defined}, $\Phi$ is well-defined.

From Lemma~\ref{contraction}, $\Phi^2$ is a contraction on $[0,1]^{\cA \cup \cP}$.

\noindent Then, by the Banach fixed-point theorem, $\Phi^2$ admits a unique fixed point $v^\ast$, and for any initial valuation $v^{(0)}$,
\[
\lim_{k\to\infty} \Phi^{2k}(v^{(0)}) = v^\ast.
\]

Moreover,
\[
\Phi^{2k+1}(v^{(0)}) = \Phi(\Phi^{2k}(v^{(0)})).
\]
Since $\Phi$ is Lipschitz continuous, it is continuous, hence
\[
\lim_{k\to\infty} \Phi^{2k+1}(v^{(0)}) = \Phi(v^\ast).
\]

It remains to show that $\Phi(v^\ast)=v^\ast$. Indeed, since
\[
\Phi^2(v^\ast)=v^\ast,
\]
we apply $\Phi$ to both sides:
\[
\Phi(\Phi^2(v^\ast)) = \Phi(v^\ast),
\]
which gives
\[
\Phi^2(\Phi(v^\ast)) = \Phi(v^\ast).
\]
Hence $\Phi(v^\ast)$ is also a fixed point of $\Phi^2$.
By uniqueness of the fixed point of $\Phi^2$, we conclude
\[
\Phi(v^\ast)=v^\ast.
\]

Therefore both subsequences converge to $v^\ast$, and the full sequence $v^{(k+1)}=\Phi(v^{(k)})$ converges to $v^\ast$.
\end{proof}

\subsection{Proofs of Theorems}\label{sec:theorems}

\begin{mytheorem}\label{th:com}
	The eleven principles are compatible.     
\end{mytheorem}

\begin{proof}
By Theorem~\ref{th:instances:axioms}, the semantics $\bS_2$ satisfies all the principles. 
\end{proof}

\begin{mytheorem}\label{thm:existence} 
$\forall \mbb{E}_1 \in \pm$ and $\forall \mbb{E}_2 \in \am$, there exists a mutually recursive semantics 
$\bS$ that is based on $\la\mbb{E}_1,\mbb{E}_2\ra$. 
\end{mytheorem}

\begin{proof}
The proof of this result amounts to show that the semantics operator $\Phi$ from Definition~\ref{def:Phi} 
admits at least one fixed point in $X = [0,1^{\cA \cup \cP}$, with $\bHpcomp$. The set $X$ is non-empty and compact and convex. From Lemma~\ref{continuity}, the function $\Phi : X \to X$ is continuous. 
By Brouwer’s fixed point theorem, 
$\Phi$ has at least one fixed point
$v^\ast \in X$, i.e., $\Phi(v^\ast) = v^\ast.$
\end{proof}


\begin{mytheorem}\label{thm:acyclic} 
If $\forall \bG \in \wag$, $\bG$ is acyclic, then 
for every $\mbb{E}_1 \in \pm$ and every $\mbb{E}_2 \in \am$, there exists a unique mutually recursive semantics $\bS$ based on $\la\mbb{E}_1,\mbb{E}_2\ra$. 
\end{mytheorem}


\begin{proof}
Let $\bHpcomp$ be a cyclic. 
Then, there exists a \emph{topological ordering} of its nodes:
\[
x_1, x_2, \dots, x_m,
\]
such that $m = |\cA| + |\cP|$ and for any edge $(x_i,x_j)$, we have $i < j$. 
In other words, any node appears \emph{after all its dependencies} in this order.

\medskip
\noindent 
We define $\delta_\bG^\bS$ along the topological order.

\begin{enumerate}
    \item \emph{Base case:} $x_1$ has no predecessors. 
    \begin{itemize}
        \item If $x_1 \in \cP$, then $\attp(x_1) = \emptyset$, then:
        \[
        \delta_\bG^\bS(x_1) = \f(\ww(x_1), \g()) = \f(\ww(x_1), 0) = \ww(x_1),
        \]
        (from Property~\ref{propy:g}, $\g() = 0$ and by definition, $\f(x,0) = x$).    
        \item If $x_1 \in \cA$, then $\Prem(x_1) = \emptyset$, which is impossible since 
        by assumption, every argument has at least one premise.
    \end{itemize}
    
    \item \emph{Inductive step:} Suppose $\delta_\bG^\bS(x_j)$ has been defined for all $j < i$.
    
    Consider $x_i$:
    \begin{itemize}
        \item If $x_i \in \cP$, let $\attp(x_i) = \{a_1, \dots, a_n\}$. By the topological order, each $a_j$ has index $< i$, so $\delta_\bG^\bS(a_j)$ is already defined. Define
        \[
        \delta_\bG^\bS(x_i) = \f\Big(\ww(x_i), \g(\delta_\bG^\bS(a_1), \dots, \delta_\bG^\bS(a_n))\Big).
        \]
        \item If $x_i \in \cA$, let $\Prem(x_i) = \{p_1, \dots, p_k\}$. By the topological order, each $p_j$ has index $< i$, so $\delta_\bG^\bS(p_j)$ is already defined. Define
        \[
        \delta_\bG^\bS(x_i) = \ff\Big(\ww(x_i), \gp(\delta_\bG^\bS(p_1), \dots, \delta_\bG^\bS(p_k))\Big).
        \]
    \end{itemize}
\end{enumerate}

\medskip
\noindent 
By induction on the topological order, $\delta_\bG^\bS(x_i)$ is well-defined for all $i = 1,\dots,m$. 
Since the functions $\f, \g, \ff, \gp$ are deterministic, the resulting values are uniquely defined.
%
\end{proof}



\begin{mytheorem}\label{th:uniqueness}
	For every $\la\mbb{E}_1,\mbb{E}_2\ra \in \emm$,   
	there exists a unique mutually recursive semantics $\bS=\la\mbb{E}_1,\mbb{E}_2\ra$.
\end{mytheorem}

\begin{proof}
It follows from Lemma~\ref{lemma:convergence}. 
\end{proof}

%
%


\begin{mytheorem}\label{th:locality}
Let $\bS \in \emm$ and $\bHcomp$.   
For any $x \in \cA \cup \cP$, $\delta_{\bG}^{\bS}(x)$ = $\delta_{\bG_x}^{\bS}(x)$.
\end{mytheorem}

\begin{proof}
Let $x \in \cA \cup \cP$. We show that the computation of $\delta^{\bS}_{\bG}(x)$ depends exclusively on elements of the dependency sub-PAF $\bG_x$.

\medskip
By definition, $\bG_x$ contains exactly the following set of elements:
$\Dep(x) = \{x\} \cup \{ y \in \cA \cup \cP \mid$ there exists a directed path from $y$ 
to $x$ in $\bG\}.$ 
Moreover, $\bG_x$ is obtained by restricting $\cS$, $\cR$, and $\ww$ to $\Dep(x)$.

\medskip

\begin{itemize}
\item If $x \in \cP$, then 
$\delta_\bG^\bS(x) = \f\!\Bigl(\ww(x), \g\bigl(\delta_\bG^\bS(a_i)\bigr)_{a_i \in \attp(x)}\Bigr)$,
where
\[
\attp(x) = \{ a_i \in \cA \mid (a_i,x) \in \cR \},
\]
By definition of $\attp(x)$, $(a_i,x) \in \cR$, hence there exists
a directed path $a_i \to x$, which implies $a_i \in \Dep(x)$.

\item If $x \in \cA$, then 
$\delta_\bG^\bS(x) = \ff\!\Bigl(\ww(x), \gp\bigl(\delta_\bG^\bS(p_i)\bigr)_{p_i \in \Prem(x)}\Bigr)$,
$\Prem(x) = \{ p_i \in \cP \mid (p_i,x) \in \cS \}$.
Since $(p_i,x) \in \cS$, there exists a directed path $p_i \to x$,
hence $p_i \in \Dep(x)$.
\end{itemize}

Since for any $y \in \Dep(x)$, $\Dep(y) \subseteq \Dep(x)$, then 
$\delta_\bG^\bS(x)$ depends only on values of elements indexed in $\Dep(x)$. 
Furthermore,  $\Dep(x)$ is the same in both $\bG$ and $\bG_x$.

\medskip
Let $\delta': \cA_x \cup \cP_x \to [0,1]$ be the assignment of values induced in $\bG_x$.  
Since $\bG$ and $\bG_x$ coincide on all elements of $\Dep(x)$
and on all relations between them, they induce the same equations for any element $y \in \Dep(x)$. 
From Theorem~\ref{th:uniqueness}, it holds that $\delta = \delta'$. Then, 
$\delta^{\bS}_{\bG}(x) = \delta'^{\bS}_{\bG_x}(x)  = \delta^{\bS}_{\bG_x}(x)$. 
\end{proof}



\begin{mytheorem}\label{th:boundary}
Let $\bS = \la\mbb{E}_1,\mbb{E}_2\ra \in \emm$, where $\mbb{E}_1 = \la\f,\g\ra$ and $\mbb{E}_2 = \la\ff,\gp\ra$, 
and let $\bHcomp$.        
\begin{itemize}
    \item For any $p \in \cP$, $\delta_{\bG}^{\bS}(p) \in [0,\ww(p)]$.
    \item If $\forall x \in [0,1], \gp(x, \ldots, x) = x$, then for any $a \in \cA$,  
    $$\min_{1\le i \le k} \delta_{\bG}^{\bS}(p_i) \le \gp(\delta_{\bG}^{\bS}(p_1),\ldots \delta_{\bG}^{\bS}(p_k))  \le \max_{1\le i \le k} \ww(p_i),$$
    where $\Prem(x) = \{p_1, \ldots, p_k\}$, 
\end{itemize}
\end{mytheorem}


\begin{proof}
Let $\bS \in \mbb{S}^*$, $\bHcomp$, $x \in \cA \cup \cP$.
\begin{itemize}
    \item Assume $x \in \cP$. \\
    \textit{Case 1.} $\attp(x) = \emptyset$. Then, $\delta_{\bH}^{\bS}(x) = \f(\ww(x), \g())$. 
    From Property~\ref{propy:g}, $\g() = 0$ and from the property $\f(x,0) = x$, for any $x$, 
    then $\delta_{\bH}^{\bS}(x) =\ww(x)$.  \\
    \textit{Case 2.} $\attp(x) = \{a_1, \ldots, a_n\}$. We get: 
    $$\delta_{\bH}^{\bS}(x) = \f(\ww(x), \g(\delta_{\bH}^{\bS}(a_1), \ldots, \delta_{\bH}^{\bS}(a_n))).$$ 
    Let $v_i = \delta_{\bH}^{\bS}(a_i)$. Then, $\delta_{\bH}^{\bS}(x) = \f(\ww(x), \g(v_1, \ldots, v_n)).$ 
    From Property~\ref{propy:g}, $\g(v_1, \ldots, v_n) \geq 0$. Let $u = \g(v_1, \ldots, v_n).$
    We distinguish two cases: \\
    - $u = 0$. So, $\delta_{\bH}^{\bS}(x) = \f(\ww(x), 0) = \ww(x).$ \\
    - $u > 0$. We distinguish two cases: \\
    i) $\ww(x) = 0$. From Property~\ref{propy:x=0}, $\f(\ww(x), u) = \ww(x) = 0.$ \\
    ii) $\ww(x) > 0$. Since $\f$ is decreasing in its second variable, then 
    $\f(\ww(x), u) < \f(\ww(x), 0)$, so $\f(\ww(x), u) < \ww(x)$. \\
    Hence, $\delta_{\bH}^{\bS}(x) \leq \ww(x)$.

\item Assume $x \in \cA$, with $\Prem(x) = \{p_1, \ldots, p_k\}$. 
We have $\delta_{\bH}^{\bS}(x) = \ff(\ww(x), \gp(\delta_{\bH}^{\bS}(p_1), \ldots, \delta_{\bH}^{\bS}(p_k)))$. 

Assume that $\forall x \in [0,1], \gp(x, \ldots, x) = x$. 
By Property~\ref{lem:gp_bounds}, we have: 
\[
\min_{1\le i \le k} \delta_{\bH}^{\bS}(p_i) \le \gp(\delta_{\bH}^{\bS}(p_1), \ldots, \delta_{\bH}^{\bS}(p_k)) \le \max_{1\le i \le k} \delta_{\bH}^{\bS}(p_i).
\]

From the first result of this theorem, $\forall p_i \in \Prem(x)$, $\delta_{\bH}^{\bS}(p_i) \in [0,\ww(p_i)]$. 
It follows that: 
\[
\max_{1\le i \le k} \delta_{\bH}^{\bS}(p_i) \le \max_{1\le i \le k} \ww(p_i).
\]

Combining these two inequalities, we obtain:
\[
\min_{1\le i \le k} \delta_{\bH}^{\bS}(p_i) \le \gp(\delta_{\bH}^{\bS}(p_1), \ldots, \delta_{\bH}^{\bS}(p_k))   \le \max_{1\le i \le k} \ww(p_i).
\]
\end{itemize} 
\end{proof}


		

		
		

\begin{mytheorem}\label{th:axioms}
Each $\bS \in \emm$ satisfies  P-Equivalence, Maximality, Neutrality, Weakening, 
P-Proportionality, P-Reinforcement, A-Equivalence, A-Proportionality, A-Reinforcement, and Maximal-Invalidity.  
\end{mytheorem}

\begin{proof}
	Let $\bS = \langle\mbb{E}_1,\mbb{E}_2\rangle \in \emm$  
	with $\mbb{E}_1 = \langle\f,\g\rangle$ and $\mbb{E}_2 = \langle\ff,\gp\rangle$.  
    Let also $\bHcomp$. 
	
\begin{itemize}


\item \colorbox{teal!30}{Maximality}. Let $p \in \cP$ such that $\attp(p) = \emptyset$. By definition of $\bS$, $\delta_\bG^\bS(p) = \f(\ww(p), \g())$. From Property~\ref{propy:g}, $\g() = 0$. Hence, $\delta_\bG^\bS(p) = \f(\ww(p), 0)$. Since $\f(x,0) = 0$, for any $x \in [0,1]$, then $\delta_\bG^\bS(p) = \ww(p)$. 
        
        \item \colorbox{teal!30}{P-Equivalence}. Let $p, p' \in \cP$ such that: 
               i) $\ww(p) = \ww(p')$ and 
               ii) there exists a bijective function $h: \attp(p) \to \attp(p')$ such that $\forall a \in \attp(a)$, 
                   $\delta_\bG^\bS(a) = \delta_\bG^\bS(h(a))$.  So, $|\attp(p)| = |\attp(p')|$. There are two cases:
               \begin{itemize}
                   \item $\attp(p)= \attp(p') = \emptyset$. From Maximality, 
                   $\delta_\bG^\bS(p) = \ww(p)$ and $\delta_\bG^\bS(p') = \ww(p')$. From i) 
                   $\delta_\bG^\bS(p) = \delta_\bG^\bS(p')$. 
                   
                   \item $\attp(p)  \neq \emptyset$. Let $\attp(p) = \{a_1, \ldots, a_n\}$ and 
                   $\attp(p') = \{b_1, \ldots, b_n\}$. Then, 
                   $$\delta_\bG^\bS(p) = \f(\ww(p), \g(\delta_\bG^\bS(a_1), \ldots, \delta_\bG^\bS(a_n))).$$
                   From i) and ii), we get: 
                   $$\delta_\bG^\bS(p) = \f(\ww(p'), \g(\delta_\bG^\bS(h(a_1)), \ldots, \delta_\bG^\bS(h(a_n)))).$$
                   Since $\{h(a_1), \ldots, h(a_n)\} = \attp(p')$ and $\g$ is commutative (i,e., $\g(x_1,\dots,x_n) = \g(x_{\rho(1)}, \dots, x_{\rho(n)})$   
	for any permutation $\rho$ of the set $\{1,\dots,n\}$ ), then: 
                   $$\delta_\bG^\bS(p) = \f(\ww(p'), \g(\delta_\bG^\bS(b_1), \ldots, \delta_\bG^\bS(b_n))) = \delta_\bG^\bS(p').$$
               \end{itemize}    
		
        \item \colorbox{teal!30}{Neutrality}. Let $p, p' \in \cP$ such that:
        i) $\ww(p) = \ww(p')$,     
        ii) $\attp(p') = \attp(p) \cup \{a\}$, where $a \notin \attp(p)$ and $\delta_{\bG}^{\bS}(a) = 0$. 
        Let $\attp(p) = \{a_1, \ldots, a_n\}$. Then, 
        $$\delta_\bG^\bS(p') = \f(\ww(p'), \g(\delta_\bG^\bS(a_1), \ldots, \delta_\bG^\bS(a_n), \delta_\bG^\bS(a))).$$
        Since $\g(x_1, \dots, x_n) = \g(x_1,\dots,x_n,0)$ and $\delta_{\bG}^{\bS}(a) = 0$, then: 
        $$\delta_\bG^\bS(p') = \f(\ww(p'), \g(\delta_\bG^\bS(a_1), \ldots, \delta_\bG^\bS(a_n))).$$
        From i), we get: 
        $$\delta_\bG^\bS(p') = \f(\ww(p), \g(\delta_\bG^\bS(a_1), \ldots, \delta_\bG^\bS(a_n))) = \delta_{\bG}^{\bS}(p).$$

		\item \colorbox{teal!30}{P-Proportionality}. Let $p, p' \in \cP$ be such that i) $\ww(p) \geq \ww(p')$, ii) $\attp(p) = \attp(p') = \{a_1, \ldots, a_n\}$. 
        So, 
        $$\delta_\bG^\bS(p) = \f(\ww(p), \g(\delta_\bG^\bS(a_1), \ldots, \delta_\bG^\bS(a_n))),$$
        $$\delta_\bG^\bS(p') = \f(\ww(p'), \g(\delta_\bG^\bS(a_1), \ldots, \delta_\bG^\bS(a_n)).$$
        Let $v = \g(\delta_\bG^\bS(a_1), \ldots, \delta_\bG^\bS(a_n))$. 
        Then, $\delta_\bG^\bS(p) = \f(\ww(p),v)$ and $\delta_\bG^\bS(p') = \f(\ww(p'),v)$. 
        Since $\f$ is non-decreasing in its first variable, then $\delta_{\bG}^{\bS}(p) \geq \delta_{\bG}^{\bS}(p')$.

		\item \colorbox{teal!30}{P-Reinforcement}. 
        Let $p, p' \in \cP$ such that:   
\begin{itemize}
	\item [] i) $\ww(p) = \ww(p')$, 
	\item [] ii) $\attp(p) \setminus \attp(p') = \{a\}$,    
	\item [] iii) $\attp(p') \setminus \attp(p) = \{b\}$,  
	\item [] iv) $\delta_{\bG}^{\bS}(b \geq \delta_{\bG}^{\bS}(a)$.  
\end{itemize}
Let $\attp(p) = X \cup \{a\}$, $\attp(p') = X \cup \{b\}$ and $X = \{a_1, \ldots, a_n\}$. Then, 
$$\delta_\bG^\bS(p) = \f(\ww(p), \g(\delta_\bG^\bS(a_1), \ldots, \delta_\bG^\bS(a_n), \delta_\bG^\bS(a))),$$
$$\delta_\bG^\bS(p') = \f(\ww(p'), \g(\delta_\bG^\bS(a_1), \ldots, \delta_\bG^\bS(a_n), \delta_\bG^\bS(b))).$$
Let $v_i = \delta_\bG^\bS(a_i)$, $u = \delta_\bG^\bS(a)$ and $u' = \delta_\bG^\bS(b)$. 
From i), 
$$\delta_\bG^\bS(p) = \f(\ww(p), \g(v_1, \ldots, v_n, u)),$$
$$\delta_\bG^\bS(p') = \f(\ww(p), \g(v_1, \ldots, v_n, u')).$$
Since $u' \geq u$, 
then $\g(v_1, \ldots, v_n, u') \geq \g(v_1, \ldots, v_n, u)$. 
Since $\f$ is non-increasing in its second variable, we get: 
$\delta_{\bG}^{\bS}(p) \geq \delta_{\bG}^{\bS}(p')$.

\item \colorbox{teal!30}{Weakening}. Let $p \in \cP$ be such that 
            i) $\ww(p) > 0$, and 
            ii) $\exists a \in \attp(p)$ with $\delta_{\bG}^{\bS}(a) > 0$. 
            From Theorem~\ref{th:boundary}, $\delta_{\bG}^{\bS}(p) \in [0, \ww(p)]$.


\item \colorbox{teal!30}{Maximal Invalidity.} Let $a \in \cA$ such that 
$\forall p \in \Prem(a)$, $\delta_\bG^\bS(p) = 0$. 
We know that $\delta_\bG^\bS(a) = \ff(\ww(a), \gp(\delta_\bG^\bS(p_1), \ldots, \delta_\bG^\bS(p_k)))$, where 
$\Prem(a) = \{p_1, \ldots, p_k\}$. Then, 
$$\delta_\bG^\bS(a) = \ff(\ww(a), \gp(0, \ldots, 0)).$$
Since $\gp$ is an aggregation operator, then $\gp(0, \ldots, 0) = 0$. 
Then, $\delta_\bG^\bS(a) = \ff(\ww(a), 0)$. By definition of $\bS$, $\forall x \in [0,1]$, 
$\ff(x,0) = 0$. Hence, $\delta_\bG^\bS(a) = 0$.

\item \colorbox{teal!30}{A-Equivalence}. Let $a, b \in \cA$ such that: 
 i) $\ww(a) = \ww(b)$ and 
ii) there exists a bijective function $h: \Prem(a) \to \Prem(b)$ such that $\forall p \in \Prem(a)$, 
    $\delta_\bG^\bS(p) = \delta_\bG^\bS(h(p))$.  So, $|\Prem(a)| = |\Prem(b)|$. 
    Let $\Prem(a) = \{p_1, \ldots, p_k\}$ and $\Prem(b) = \{p'_1, \ldots, p'_k\}$ with $k \geq 1$ (as by 
    assumption, every argument has at least one premise).
    Then, 
    $$\delta_\bG^\bS(a) = \ff(\ww(a), \gp(\delta_\bG^\bS(p_1), \ldots, \delta_\bG^\bS(p_k))).$$
    From i) and ii), we get: 
    $$\delta_\bG^\bS(a) = \ff(\ww(b), \gp(\delta_\bG^\bS(h(p_1)), \ldots, \delta_\bG^\bS(h(p_k)))).$$
    Since $\{h(a_1), \ldots, h(a_n)\} = \Prem(b)$ and $\gp$ is commutative, then: 
    $$\delta_\bG^\bS(a) = \ff(\ww(b), \gp(\delta_\bG^\bS(p'_1), \ldots, \delta_\bG^\bS(p'_k))) = \delta_\bG^\bS(b).$$
  
\item \colorbox{teal!30}{A-Reinforcement}. 
        Let $a, b \in \cA$ such that:   
\begin{itemize}
	\item [] i) $\ww(a) = \ww(b)$, 
	\item [] ii) $\Prem(a) \setminus \Prem(b) = \{p\}$,    
	\item [] iii) $\Prem(b) \setminus \Prem(a) = \{p'\}$,  
	\item [] iv) $\delta_{\bG}^{\bS}(p) \geq \delta_{\bG}^{\bS}(p')$, 
\end{itemize}

Let $\Prem(a) = X \cup \{p\}$, $\Prem(b) = X \cup \{p'\}$ and $X = \{p_1, \ldots, p_n\}$. Then, 
$$\delta_\bG^\bS(a) = \ff(\ww(a), \gp(\delta_\bG^\bS(p_1), \ldots, \delta_\bG^\bS(p_n), \delta_\bG^\bS(p))),$$
$$\delta_\bG^\bS(b) = \ff(\ww(b), \gp(\delta_\bG^\bS(p_1), \ldots, \delta_\bG^\bS(p_n), \delta_\bG^\bS(p'))).$$
Let $v_i = \delta_\bG^\bS(p_i)$, $u = \delta_\bG^\bS(p)$ and $u' = \delta_\bG^\bS(p')$. 
From i), 
$$\delta_\bG^\bS(a) = \ff(\ww(a), \gp(v_1, \ldots, v_n, u)),$$
$$\delta_\bG^\bS(b) = \ff(\ww(b), \gp(v_1, \ldots, v_n, u')).$$
Since $u > u'$ and $\g$ is strictly increasing, then: 
$$\g(v_1, \ldots, v_n, u) > \g(v_1, \ldots, v_n, u').$$
%
Since $\f$ is non-decreasing in its second variable, we get: 
$\delta_{\bG}^{\bS}(a) \geq \delta_{\bG}^{\bS}(b)$.

\item \colorbox{teal!30}{A-Proportionality}. Let $a, b \in \cA$ be such that i) $\ww(a) \geq \ww(b)$, 
ii) there exists a bijective function $h: \Prem(a) \to \Prem(b)$ such that 
    $\forall p \in \Prem(a)$, 
    $\delta_\bG^\bS(p) = \delta_\bG^\bS(h(p))$.  So, $|\Prem(a)| = |\Prem(b)|$. Let $\Prem(a) = \{p_1, \ldots, p_k\}$ and $\Prem(b) = \{p'_1, \ldots, p'_k\}$ with $k \geq 1$. We have:

$$\delta_\bG^\bS(a) = \ff(\ww(a), \gp(\delta_\bG^\bS(p_1), \ldots, \delta_\bG^\bS(p_n))),$$
$$\delta_\bG^\bS(b) = \ff(\ww(b), \gp(\delta_\bG^\bS(p'_1), \ldots, \delta_\bG^\bS(p'_n))).$$
From the bijection $h$ and commutativity of $\gp$, we get: 
$$\gp(\delta_\bG^\bS(p_1), \ldots, \delta_\bG^\bS(p_n))$$ $$=  
\gp(\delta_\bG^\bS(h(p_1)), \ldots, \delta_\bG^\bS(h(p_n))) $$ 
$$ = 
\gp(\delta_\bG^\bS(p'_1), \ldots, \delta_\bG^\bS(p'_n)).$$
Let $v = \gp(\delta_\bG^\bS(p_1), \ldots, \delta_\bG^\bS(p_n))$. Then, 
$$\delta_\bG^\bS(a) = \ff(\ww(a), v) \qquad  \delta_\bG^\bS(b) = \ff(\ww(b), v).$$
From i) and since $\ff$ is non decreasing in its first variable, then  
$\delta_\bG^\bS(a) \geq \delta_\bG^\bS(b)$. 
\end{itemize}	
\end{proof}

\begin{mytheorem}\label{th:axiomsbis}
Let $\bS \in \emm$ such that $\bS = \la \la\f,\g\ra, \la\ff,\gp\ra\ra$. 
If $\forall x_1, \ldots, x_n \in [0,1]$, $\gp(x_1, \ldots, x_n) = 0$ whenever 
$\min\limits_{1 \leq i \leq n} x_i = 0$, then $\bS$ satisfies Minimal Invalidity.  
\end{mytheorem}

\begin{proof}
Let $\bS = \langle\mbb{E}_1,\mbb{E}_2\rangle \in \emm$  
with $\mbb{E}_1 = \langle\f,\g\rangle$ and $\mbb{E}_2 = \langle\ff,\gp\rangle$.  
Let also $\bHcomp$.  

Assume that $\forall (x_1, \ldots, x_n) \in [0,1]^n$, 
$\gp(x_1, \ldots, 0, \ldots, x_n) = 0$. 

Let $a \in \cA$ such that $\exists p \in \Prem(a)$ with $\delta_\bG^\bS(p) = 0$. 
We know that $\delta_\bG^\bS(a) = \ff(\ww(a), \gp(\delta_\bG^\bS(p_1), \ldots, \delta_\bG^\bS(p_k)))$, where 
$\Prem(a) = \{p_1, \ldots, p_k\}$. Then, $\gp(\delta_\bG^\bS(p_1), \ldots, \delta_\bG^\bS(p_k)) = 0$ and 
$\delta_\bG^\bS(a) = \ff(\ww(a),0)$. Since $\forall x \in [0,1]$, $\ff(x,0) = 0$, then 
$\delta_\bG^\bS(a) = 0$, which shows that $\bS$ satisfies Minimal Invalidity. 
\end{proof}


\begin{mytheorem}\label{th:convergence}
Let $\bS = \la\mbb{E}_1, \mbb{E}_2\ra \in \emm$ be a mutually recursive semantics, where 
$\mbb{E}_1 = \langle\f,\g\rangle$ and $\mbb{E}_2 = \langle\ff,\gp\rangle$, $\bHcomp$ and $x \in \cA \cup \cP$.  
We define the sequence $\{\sigma(x)^{(n)}\}_{n=1}^{+\infty}$  in the following way:
\begin{itemize}
	\item  $\sigma(x)^{1}=\ww(x)$.
	
	\item  $\sigma(x)^{n+1}$ = $\f(\ww(x), \g(\sigma(a_1)^{n}, \dots, \sigma(a_n)^{n}))$, if $x \in \cP$.

	\item  $\sigma(x)^{n+1}$ = $\ff(\ww(x), \gp(\sigma(p_1)^{n}, \dots, \sigma(p_k)^{n}))$, if $x \in \cA$.
\end{itemize}
$\{a_1, \ldots, a_n\} = \attp(x)$ and $\{p_1, \ldots, p_k\} = \Prem(x)$.  
The following properties hold:
\begin{enumerate}
	\item $\{\sigma(x)^{n}\}_{n=1}^{+\infty}$  converges, 
	\item  $\lim\limits_{n\to +\infty}\sigma(x)^{n} = \delta_{\bG}^{\bS}(x).$
\end{enumerate}
\end{mytheorem}

\begin{proof}
	It follows from Lemma~\ref{lemma:convergence}. 
\end{proof}



\begin{mytheorem}\label{complexity}
Let $\bS = \la\la\f, \g\ra, \la\ff, \gp\ra\ra \in \emm$  such that 
$\f, \g, \ff, \gp$ can be evaluated in polynomial time in the number of their inputs. Let $\bG = \langle \cA, \cP, \cS, \cR, \ww \rangle \in \wag$ 
with $n = |\cA| + |\cP|$ and  $d_{\max} = \max(|\cA|, |\cP|)$. 
\noindent For any desired precision $\varepsilon > 0$, the computational complexity of computing $\bS$ is  
$O\big(n \cdot d_{\max} \cdot \log(1/\varepsilon)\big)$. 
\end{mytheorem}

\begin{proof}
Let $\bS \in \emm$ be such that $\f, \g, \ff, \gp$ that can be evaluated in polynomial time in the number of 
their inputs.  
Let $\bG = \langle \cA, \cP, \cS, \cR, \ww \rangle \in \wag$, $n = |\cA| + |\cP|$ and $d_{\max} = \max(|\cA|, |\cP|)$. Assume a desired precision $\varepsilon > 0$. 

From Lemma~\ref{lemma:convergence}, the computation proceeds by iterating $\Phi$ until convergence where 
for any initial valuation $v^{(0)}\in [0,1]^{\cA \cup \cP}$, 
$v^{(k+1)}=\Phi(v^{(k)})$.
 
\begin{itemize}
\item \emph{Cost per iteration:} Each $x \in \cA \cup \cP$,  $x$ has at most $d_{\max}$ incoming edges, then 
       the cost per node is $O(d_{\max})$, giving a total cost per iteration of $O(n \cdot d_{\max})$.

\item \emph{Number of iterations:} As $\Phi^2$ is a strict contraction, the sequence $v^{(k)}$ converges geometrically to the fixed point $v^\ast$:
\[
\|v^{(k)} - v^\ast\|_\infty \le L^k \|v^{(0)} - v^\ast\|_\infty,
\]
for some $0 < L < 1$. Hence, to reach precision $\varepsilon$ in the infinity norm, it suffices to perform
\[
k = O(\log(1/\varepsilon))
\]
iterations.

\item \emph{Total complexity:} Multiplying cost per iteration by the number of iterations gives
\[
O(n \cdot d_{\max} \cdot \log(1/\varepsilon)).
\]
\end{itemize}
\end{proof}


\begin{mytheorem}\label{th:instances}
It holds that $\bS_1, \bS_2 \in \emm$. 	
\end{mytheorem}

\begin{proof}
It follows from Propositions~\ref{f_min}, \ref{g_max}, \ref{ff_min}, \ref{ff-prod},  \ref{gp_min},  and \ref{gp-sum}.
\end{proof}


\begin{mytheorem}\label{th:instances:axioms}
$\bS_1$ satisfies the ten mandatory principles and violates Minimal Invalidity. 
$\bS_2$ satisfies all principles. 	
\end{mytheorem}

\begin{proof}
From Theorem~\ref{th:axioms}, $\bS_1$ and $\bS_2$ satisfy the ten mandatory principles.
From Theorem~\ref{th:axiomsbis}, $\bS_2$ satisfies Minimal Invalidity. 

Consider now a PAF made of a single argument $a$, which has two premises $p_1, p_2$;  
$\ww(a) = \ww(p_1) = 1$ and  $\ww(p_2) = 0$. Consider $\alpha = 0.5$. The semantics $\bS_1$ 
assigns the values 1 and 0 to $p_1$ and $p_2$, respectively. The value of $a$ is $\min(\ww(a),\alpha \times \frac{1}{2}) =  0.25$, 
which shows that $\bS_1$ violates Minimal Invalidity.
\end{proof}
\subsection{Proofs of Propositions}


\begin{proposition}\label{f_min}
Let $\f:[0,1]^2 \to [0,1]$ be defined by
\[
\f(x,y) = \min(x, 1-y).
\]
\begin{itemize}
\item Then $\f$ is Lipschitz continuous with respect to the supremum norm $\|\cdot\|_\infty$, with Lipschitz constant $L_\f = 1$.
\item $\f(x_1,y) > \f(x_2,y)$  if $x_1 > x_2$.  
\item $\f(x,y_1) > \f(x,y_2)$  if $y_1 < y_2$ and $x \neq 0$.
\item $\f(x,0) = x$. 
\item $\f$ is continuous in the second variable. 
\end{itemize}
\end{proposition}

\begin{proof}
Let $\f:[0,1]^2 \to [0,1]$ be defined by
\[
\f(x,y) = \min(x, 1-y).
\]
\begin{itemize}
\item
For any $(x_1,y_1), (x_2,y_2) \in [0,1]^2$, define $z_1 = 1 - y_1$ and $z_2 = 1 - y_2$. Then
\[
\f(x_1,y_1) = \min(x_1,z_1), \quad \f(x_2,y_2) = \min(x_2,z_2).
\]

Using the standard property of the $\min$ function, $\forall a_1,b_1,a_2,b_2 \in \mathbb{R}$,
\[
|\min(a_1,b_1) - \min(a_2,b_2)| \le \max(|a_1-a_2|, |b_1-b_2|), 
\]
we obtain
\[
|\f(x_1,y_1)-\f(x_2,y_2)| = |\min(x_1,z_1) - \min(x_2,z_2)|\] \[ \le \max(|x_1-x_2|, |z_1-z_2|).
\]

Since $z_i = 1-y_i$, we have $|z_1-z_2| = |y_1-y_2|$. Therefore,
\[
|\f(x_1,y_1)-\f(x_2,y_2)| \le \]\[\max(|x_1-x_2|, |y_1-y_2|) = \|(x_1,y_1)-(x_2,y_2)\|_\infty.
\]

Hence, $\f$ is Lipschitz continuous with Lipschitz constant $L_\f = 1$.

\item 
    Let $y \in [0,1]$ be fixed, and let $x_1 > x_2$. Then
    \[
    \f(x_1,y) = \min(x_1, 1-y), \quad \f(x_2,y) = \min(x_2, 1-y).
    \]
    There are two cases:
    \begin{itemize}
        \item If $x_2 \le 1-y$, then $x_1 > x_2 \implies x_1 \le 1-y$ or $x_1 > 1-y$. In either case, we have
        \[
        \f(x_1,y) \ge \f(x_2,y),
        \] 
        with strict inequality if $x_1 \le 1-y$.  
        \item If $x_2 > 1-y$, then $\f(x_2,y) = 1-y$. Since $x_1 > x_2 > 1-y$, $\f(x_1,y) = 1-y = \f(x_2,y)$.
    \end{itemize}
    Therefore, in general, $\f(x_1,y) \ge \f(x_2,y)$, with strict inequality whenever $x_1$ does not exceed $1-y$. 

\item 
  \ Let $x \in (0,1]$ be fixed and $y_1 < y_2$. Then
    \[
    \f(x,y_1) = \min(x, 1-y_1), \quad \f(x,y_2) = \min(x, 1-y_2).
    \]
    Since $y_1 < y_2$, we have $1-y_1 > 1-y_2$. Taking the minimum with $x > 0$, we get
    \[
    \f(x,y_1) \ge \f(x,y_2),
    \]
    with strict inequality if $x > 1-y_2$. This shows that $\f$ is non-increasing in $y$, and strictly decreasing in $y$ for $x$ not too small. 

\item $\f(x,0) = x$ as $\min(x,1) = x$. 

\item 
    Fix $x \in [0,1]$. The function $y \mapsto \f(x,y) = \min(x, 1-y)$ is the minimum of two continuous functions:
    \[
    y \mapsto x \quad \text{and} \quad y \mapsto 1-y.
    \]  
    Since the minimum of continuous functions is continuous, $\f$ is continuous in $y$. 
\end{itemize}
\end{proof}


\begin{proposition}\label{g_max}
Let $\g:[0,1]^n \rightarrow [0,1]$ be such that $\g(x_1,\ldots,x_n)=\max_{i=1,\ldots,n} x_i$.
\begin{itemize}
\item $\g$ is Lipschitz continuous with respect to the supremum norm 
      $\|\cdot\|_\infty$, with Lipschitz constant $L_\g = 1$.
\item $\g(0,\dots,0) = 0$.
\item $\g(x_1,\dots,x_n, 0) = \g(x_1,\dots,x_n)$.
\item If $y \le z$, then $\g(x_1,\dots,x_n,y) \le \g(x_1,\dots,x_n,z)$.
\item $\g$ is commutative.
\item $\max$ is continuous.
\end{itemize}
\end{proposition}

\begin{proof}
Let $\g:[0,1]^n \rightarrow [0,1]$ be such that $\g(x_1,\ldots,x_n)=\max\limits_{i=1,\ldots,n} x_i$.
\begin{itemize}
\item Let $x=(x_1,\ldots,x_n)$ and $y=(y_1,\ldots,y_n)$ be arbitrary elements of $[0,1]^n$.
Let $i^\ast \in \{1,\ldots,n\}$ be such that
\[
\g(x) = x_{i^\ast}.
\]
Then we have
\[
\begin{aligned}
\g(x) - \g(y)
&= x_{i^\ast} - \max_{j=1,\ldots,n} y_j \\
&\le x_{i^\ast} - y_{i^\ast} \\
&\le |x_{i^\ast} - y_{i^\ast}| \\
&\le \|x-y\|_\infty .
\end{aligned}
\]
By symmetry, exchanging the roles of $x$ and $y$ yields
\[
\g(y) - \g(x) \le \|x-y\|_\infty.
\]
Combining both inequalities, we obtain
\[
|\g(x)-\g(y)| \le \|x-y\|_\infty.
\]
Hence, $\g$ is Lipschitz continuous with Lipschitz constant $L_\g = 1$.

\item $\max(0,\dots,0) = 0$.
\item Let $y \le z$. Then $\max(x_1,\dots,x_n,y) \le \max(x_1,\dots,x_n,z)$.
\item The $\max$ function is commutative since permuting the inputs does not change the maximum.
\item The $\max$ function is continuous on $[0,1]^n$.
\end{itemize}
\end{proof}

\begin{proposition}\label{ff_min}
Let $\ff:[0,1]^2 \to [0,1]$ be defined by
\[
\ff(x,y) = \min(x,y).
\]
Then $\ff$ is Lipschitz continuous on $[0,1]^2$ with respect to the supremum norm $\|\cdot\|_\infty$, with Lipschitz constant $L_{\ff} = 1$.
\end{proposition}

\begin{proof}
Let $(x_1,y_1),(x_2,y_2) \in [0,1]^2$. Without loss of generality, assume $\min(x_1,y_1) = x_1$. Then
\[
|\min(x_1,y_1) - \min(x_2,y_2)| = |x_1 - \min(x_2,y_2)| \le |x_1 - x_2| \]
\[\le \max\{|x_1 - x_2|, |y_1 - y_2|\}.
\]

The argument is symmetric if $\min(x_1,y_1) = y_1$. Therefore, in all cases,
\[
|\min(x_1,y_1) - \min(x_2,y_2)| \le \|(x_1, y_1) - (x_2, y_2)\|_\infty.
\]

Hence, $\ff$ is Lipschitz continuous with Lipschitz constant $L_{\ff} = 1$.
\end{proof}


\begin{proposition}\label{ff-prod}
Let $\ff:[0,1]^2 \to [0,1]$ be defined by
\[
\ff(x,y) = \alpha x y, \quad \alpha \in \left(0,\frac{1}{2}\right).
\]
Then $\ff$ is Lipschitz continuous on $[0,1]^2$ with respect to the supremum norm $\|\cdot\|_\infty$, with Lipschitz constant $L_{\ff} = 2\alpha < 1$.
\end{proposition}

\begin{proof}
Let $\ff:[0,1]^2 \to [0,1]$ be defined by
\[
\ff(x,y) = \alpha x y, \quad \alpha \in \left(0,\frac12\right).
\]

We show that $\ff$ is Lipschitz continuous with respect to the sup norm 
\(\|(x_1,y_1)-(x_2,y_2)\|_\infty = \max(|x_1-x_2|,|y_1-y_2|)\).

For any $(x_1,y_1),(x_2,y_2) \in [0,1]^2$, we have
\[
|\ff(x_1,y_1) - \ff(x_2,y_2)| =\]\[
\alpha |x_1 y_1 - x_2 y_2|
= \alpha | x_1(y_1 - y_2) + y_2 (x_1 - x_2) |.
\]

By the triangle inequality,
\[
| x_1(y_1 - y_2) + y_2 (x_1 - x_2) | \le |x_1||y_1 - y_2| + |y_2||x_1 - x_2|.
\]

Since $x_1, y_2 \in [0,1]$, this gives
\[
| x_1(y_1 - y_2) + y_2 (x_1 - x_2) | \le |x_1 - x_2| + |y_1 - y_2|.
\]

Finally, using the inequality
\[
|x_1 - x_2| + |y_1 - y_2| \le 2 \max(|x_1-x_2|, |y_1 - y_2|) \]
\[= 2 \|(x_1,y_1) - (x_2,y_2)\|_\infty,
\]
we obtain
\[
|\ff(x_1,y_1) - \ff(x_2,y_2)| \le 2 \alpha \, \|(x_1,y_1) - (x_2,y_2)\|_\infty.
\]

Thus, $\ff$ is Lipschitz continuous with respect to the sup norm, with Lipschitz constant $L = 2\alpha < 1$.

\begin{enumerate}
    \item \textbf{Increasing in $x$:} $\ff(x_1,y) - \ff(x_2,y) = k (x_1 - x_2) y \ge 0$, strictly positive if $y>0$.
    \item \textbf{Increasing in $y$:} $\ff(x,y_1) - \ff(x,y_2) = k x (y_1 - y_2) \ge 0$, strictly positive if $x>0$.
    \item \textbf{Continuity in $y$:} $\ff(x,y) = k x y$ is linear in $y$, hence continuous.
    \item \textbf{Boundary at $y=0$:} $\ff(x,0) = k x \cdot 0 = 0$.
\end{enumerate}
\end{proof}

\begin{proposition}\label{gp_min}
Let $\gp:[0,1]^n \rightarrow [0,1]$ be such that $\g(x_1,\ldots,x_n)=\min\limits_{i=1,\ldots,n} x_i$.
\begin{itemize}
\item $\gp$ is Lipschitz continuous with respect to the supremum norm 
      $\|\cdot\|_\infty$, with Lipschitz constant $L_{\gp} = 1$.
\item $\gp(0,\dots,0) = 0$.
\item If $y \le z$, then $\gp(x_1,\dots,x_n,y) \le \gp(x_1,\dots,x_n,z)$.
\item $\gp$ is commutative.
\item $\min$ is continuous.
\end{itemize}
\end{proposition}

\begin{proof}
Let $\gp:[0,1]^n \rightarrow [0,1]$ be such that $\g(x_1,\ldots,x_n)=\min\limits_{i=1,\ldots,n} x_i$. 

\begin{itemize} 
\item
Let $x=(x_1,\ldots,x_n)$ and $y=(y_1,\ldots,y_n)$ be arbitrary elements of $[0,1]^n$.
Let $i^\ast \in \{1,\ldots,n\}$ be such that
\[
\gp(x) = x_{i^\ast}.
\]
Then we have
\[
\begin{aligned}
\gp(x) - \gp(y)
&= x_{i^\ast} - \min_{j=1,\ldots,n} y_j \\
&\le x_{i^\ast} - y_{i^\ast} \\
&\le |x_{i^\ast} - y_{i^\ast}| \\
&\le \|x-y\|_\infty .
\end{aligned}
\]
By symmetry, exchanging the roles of $x$ and $y$ yields
\[
\gp(y) - \gp(x) \le \|x-y\|_\infty.
\]
Combining both inequalities, we obtain
\[
|\gp(x)-\gp(y)| \le \|x-y\|_\infty.
\]
Therefore, $\gp$ is Lipschitz continuous with Lipschitz constant $L_{\gp} = 1$.

   \item $\min(0,\dots,0) = 0$.
    \item Let $y \le z$. Then $\min(x_1,\dots,x_n,y) \le \min(x_1,\dots,x_n,z)$.
    \item The $\min$ function is commutative, that is permuting the inputs does not change the minimum.
    \item The $\min$ function is continuous on $[0,1]^n$.
\end{itemize}
\end{proof}


\begin{proposition}\label{gp-sum} 
Let $\gp:[0,1]^n \to [0,1]$ be defined by
\[
\gp(x_1,\dots,x_n) = \alpha \frac{\sum_{i=1}^n x_i}{n}, \quad \alpha \in (0,1).
\]

\begin{itemize}
\item $\gp$ is Lipschitz continuous with respect to the supremum norm 
      $\|\cdot\|_\infty$, with Lipschitz constant $L_{\gp} = \alpha < 1$.
\item $\gp(0,\dots,0) = 0$.
\item If $y \le z$, then $\gp(x_1,\dots,x_n,y) \le \gp(x_1,\dots,x_n,z)$.
\item $\gp$ is commutative.
\item $\gp$ is continuous.
\end{itemize}
\end{proposition}

\begin{proof}
Let $\gp:[0,1]^n \to [0,1]$ be defined by
\[
\gp(x_1,\dots,x_n) = \alpha \frac{\sum_{i=1}^n x_i}{n}, \quad \alpha \in (0,1).
\]
\begin{itemize}
\item Let $\mathbf{x}=(x_1,\dots,x_n)$ and $\mathbf{y}=(y_1,\dots,y_n)$ be arbitrary vectors in $[0,1]^n$. Then
\[
\begin{aligned}
|\gp(\mathbf{x}) - \gp(\mathbf{y})| 
&= \alpha \left| \frac{\sum_{i=1}^n x_i}{n} - \frac{\sum_{i=1}^n y_i}{n} \right| \\
&= \alpha \frac{1}{n} \left| \sum_{i=1}^n (x_i - y_i) \right| \\
&\le \alpha \frac{1}{n} \sum_{i=1}^n |x_i - y_i| \\
&\le \alpha \frac{1}{n} \sum_{i=1}^n \|\mathbf{x}-\mathbf{y}\|_\infty \\
&= \alpha \, \|\mathbf{x}-\mathbf{y}\|_\infty.
\end{aligned}
\]

Therefore, $\gp$ is Lipschitz continuous with Lipschitz constant $L_{\gp} = \alpha < 1$.

\item $\alpha\frac{1}{n}\sum_i 0 = 0$.
\item Let $y \le z$. Then
    \[
    \alpha \frac{\sum_{i=1}^n x_i + y}{n+1} \le \alpha \frac{\sum_{i=1}^n x_i + z}{n+1}.
    \]
\item The function is commutative as the sum is commutative. 
\item The is continuous on $[0,1]^n$ since it is Lipschitz continuous.
\end{itemize}
\end{proof}

\section*{Acknowledgments}

This work was supported by the AI Interdisciplinary Institute
ANITI, funded by the French program AI Cluster – ANR-23-IACL-0002.   
\bibliographystyle{plain}
\bibliography{biblio}

\end{document}